\pdfoutput=1
\documentclass[10pt,twocolumn,letterpaper]{article}
\usepackage[T1]{fontenc}

\usepackage[pagenumbers]{cvpr}

\usepackage{multirow}
\usepackage{nicefrac}
\usepackage{url}
\usepackage{microtype}
\usepackage{placeins}
\usepackage{needspace}
\usepackage{tikz}

\definecolor{cvprblue}{rgb}{0.21,0.49,0.74}
\usepackage[pagebackref,breaklinks,colorlinks,allcolors=cvprblue]{hyperref}
\hypersetup{pdftitle={What Are Twenty Balanced Labels per Class Worth in Long-Tailed Recognition?},pdfauthor={Thomas Gorges, Vincent Christlein}}

\title{What Are Twenty Balanced Labels per Class Worth in Long-Tailed Recognition?}

\author{Thomas Gorges, Vincent Christlein \\
Pattern Recognition Lab, Friedrich-Alexander-Universit\"at Erlangen-N\"urnberg, Germany\\
{\tt\small thomas.gorges@fau.de}
}

\makeatletter\newcommand{\settabletype}{\def\@captype{table}}\makeatother
\begin{document}
\maketitle
\begin{abstract}
In long-tailed recognition, the benchmarks Places-LT and ImageNet-LT provide a class-balanced validation split of 20 images per class, 7,300 and 20,000 labels in total.
The classifier-stage comparisons we audited use it to select hyperparameters or checkpoints, to estimate the class prior, or to meta-learn example weights or augmentation covariances.
However, none reports fitting a classifier on it alone.
We audit this label use and compare fourteen classifier-stage mechanisms under one retraining routine, each using the split only for selection (\emph{selection-only}), and ten of them also in a \emph{split-fitting} variant that fits the classifier on the split as well.
On our checkpoints, classifier retraining (cRT), warm-started from the first-stage classifier, gains $3.67$ and $1.40$ points in balanced accuracy from fitting on the split.
These gains exceed the $2.54$ and $0.26$ points by which the strongest selection-only mechanism, an oracle comparator selected on test, leads cRT.
With the same balanced labels and learning-rate selection, a refit of the checkpoint's classifier on the split alone and cRT trained on the long-tailed set plus the split differ by at most $0.20$ points, within class-bootstrap intervals that include zero, and by at most $0.17$ points on six released checkpoints.
When the same $k$ labels per class must serve fitting and selection alike, both overtake tuned logit adjustment from five to ten labels per class onward, with class-bootstrap support.
Comparisons that mix split-fitting and selection-only methods may therefore conflate classifier-stage mechanisms with their balanced-label use.
For benchmarks that provide the balanced split, we recommend separate tracks for selection-only and split-fitting methods.
In addition, each method should report how it uses the split and be compared with baselines that use the same labels.
\end{abstract}
\section{Introduction}
\label{sec:intro}

\begin{figure}[t]
\centering
\begin{tikzpicture}[font=\sffamily\scriptsize, >=stealth,
  src/.style={draw, rounded corners=2pt, minimum width=1.08cm, minimum height=0.62cm, align=center, inner sep=1pt},
  lt/.style={src, fill=blue!12},
  sp/.style={src, fill=orange!25},
  dst/.style={draw, rounded corners=2pt, minimum width=2.4cm, minimum height=0.55cm, align=center, inner sep=1pt, fill=black!7},
  fit/.style={->, thick},
  tune/.style={->, thick, dashed},
  init/.style={->, densely dotted, thick, black!60}]
\foreach \i/\x/\name/\dst in {0/0/{ \phantomsubcaption\label{fig:panel-a}(a) Conventional}/{classifier-stage\\method}, 1/2.72/{\phantomsubcaption\label{fig:panel-b}(b) Refit}/{refit of the\\checkpoint's classifier}, 2/5.44/{\phantomsubcaption\label{fig:panel-c}(c) Equal supervision}/{classifier-stage\\method}} {
  \node[font=\sffamily\scriptsize\bfseries] at (\x+1.2,1.32) {\name};
  \node[lt] (L\i) at (\x+0.6,0.72) {LT set};
  \node[sp] (S\i) at (\x+1.8,0.72) {split};
  \node[dst] (D\i) at (\x+1.2,-0.42) {\dst};
}
\draw[fit]  (L0.south) -- (L0.south |- D0.north) node[midway, left] {fit};
\draw[tune] (S0.south) -- (S0.south |- D0.north) node[midway, right] {tune};
\draw[init] (L1.south) -- (L1.south |- D1.north) node[midway, left] {init};
\draw[fit]  (S1.south) -- (S1.south |- D1.north) node[midway, right, align=left] {fit,\\[-2pt]tune};
\draw[fit]  (L2.south) -- (L2.south |- D2.north) node[midway, left] {fit};
\draw[fit]  (S2.south) -- (S2.south |- D2.north) node[midway, right, align=left] {fit,\\[-2pt]tune};
\draw[black!50] (0.04,1.58) |- node[pos=0.75, fill=white, inner sep=1.5pt, text=black, font=\sffamily\scriptsize\itshape] {selection only} (2.36,1.66) -- (2.36,1.58);
\draw[black!50] (2.76,1.58) |- node[pos=0.75, fill=white, inner sep=1.5pt, text=black, font=\sffamily\scriptsize\itshape] {split fitting, added by this audit} (7.80,1.66) -- (7.80,1.58);
\end{tikzpicture}
\caption{\textbf{Three protocols.}
Use of the long-tailed training set (LT) and the balanced split.
\subref{fig:panel-a} Conventional: the classifier is fitted on the LT set (solid arrow), and the split only selects hyperparameters or checkpoints (dashed arrow).
\subref{fig:panel-b} Refit: the final layer is retrained on the split alone, starting from the LT-trained checkpoint shared by all protocols (dotted arrow).
\subref{fig:panel-c} Equal supervision ($+$ split in the tables): the classifier is fitted on the LT set and the split, each split image weighted like an LT image.
Not drawn: the split's other two uses, fitting calibration or meta-learning parameters (\cref{tab:auditmain}) and fitting the representation (\cref{sec:stageone}).}
\label{fig:protocols}
\end{figure}
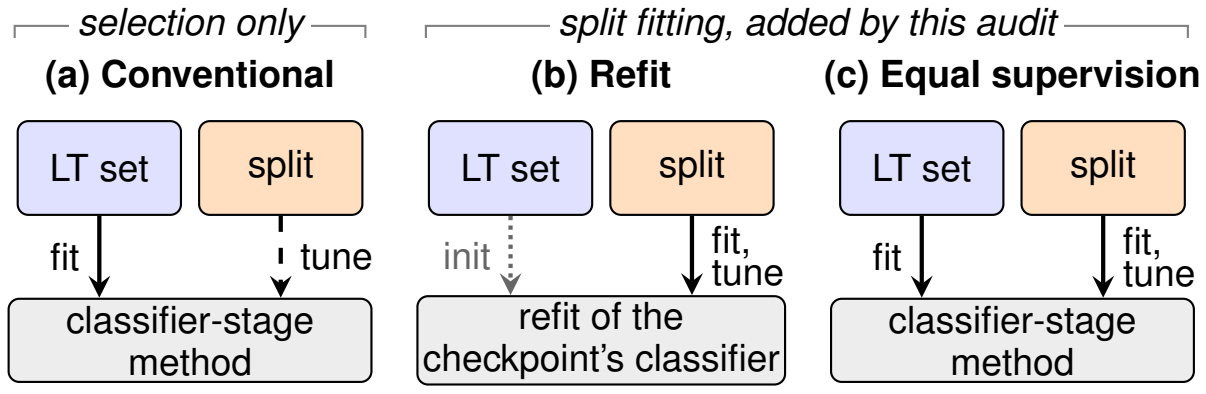

Many real-world image collections are long-tailed: a few head classes contain most samples, whereas many tail classes are rare~\cite{vanhorn2018inaturalist,liu2019large,zhang2023deep}.
Empirical risk minimization (ERM) learns a useful representation from such imbalanced data, but the resulting classifier is biased toward the head~\cite{kang2020decoupling}.
Therefore, many methods modify the classifier after training.
Specifically, they apply logit correction using the class prior~\cite{menon2021logit,ren2020balanced}, retrain the classifier (cRT) with balanced sampling or rescale its weights~\cite{kang2020decoupling,zhang2021disalign,zhong2021mislas,alshammari2022weight}, or retrain it on synthetic tail features~\cite{vigneswaran2021tailcalib,han2024ldmlr}.

Places-LT and ImageNet-LT are two standard benchmark datasets for long-tailed recognition, each comprising a long-tailed training set and a small held-out split that is balanced across classes~\cite{liu2019large}.
With 20 images per class, this split provides 7,300 labels for Places-LT and 20,000 for ImageNet-LT, corresponding to $12\%$ and $17\%$ of their long-tailed training sets.
Although all methods in a comparison have access to this split, they use it differently (\cref{fig:protocols}).
We distinguish four uses: selecting checkpoints or hyperparameters, fitting calibration or meta-learning parameters, fitting the classifier's parameters, and fitting the representation.
In the published comparisons we audited, the split is used for selection and analysis and to obtain the class prior for a post-hoc correction.
For two methods, it is also used to meta-learn example weights or augmentation covariances from ten of its images per class~\cite{jamal2020rethinking,li2021metasaug}.
However, no classifier is fitted on the split alone in any of these comparisons (\cref{tab:auditmain}).
Such training on a compact balanced held-out split is established as a CIFAR-LT~\cite{cui2019class,cao2019learning} baseline~\cite{shu2019metaweight,wei2023distributionally} and as last-layer retraining against spurious correlations~\cite{kirichenko2023last,labonte2023towards}.
Nevertheless, how this use of the shipped split alters the conclusions drawn from classifier-stage comparisons has yet to be assessed.

Instead of proposing a method, we obtain this measurement by auditing label use.
Our resource ledger (\cref{tab:ledger}) lists the resources used by each method: the gradient budget, initialization, labels for long-tailed training, and balanced labels used for selecting and fitting.
Under a single retraining routine, we compare fourteen mechanisms at the classifier stage, each with a learning rate or closed-form parameter selected using the split.
Furthermore, we examine ten of them in a split-fitting variant, with two-fold selection within the split.
The label-matched reference is the \emph{refit}: the checkpoint's linear classifier refitted using only the split.

On our checkpoints, the strongest mechanism without split fitting, selected on test, leads cRT by $2.54$ and $0.26$ points (\cref{tab:large}).
However, fitting on the split contributes $3.67$ and $1.40$ points to plain cRT.
Moreover, with label use and learning-rate selection matched, the difference between the refit and cRT $+$ split amounts to $0.20$ and $-0.08$ points.
Thus, the refit's advantage over the conventional comparison mainly reflects its reliance on the split.
Finally, in the evaluated settings, tuned logit adjustment (LA)~\cite{menon2021logit}, which uses the split only to select the scale $\tau$ of its log-prior correction, barely depends on $k$ when $k$ labels per class must serve both fitting and selection.
In contrast, with class-bootstrap support, the fitted methods overtake it starting at five to ten labels per class in these settings.

These outcomes concern the design of comparisons, not the rankings of published methods.
In particular, comparisons in which certain methods are fitted on the split, such as the meta-learning methods above, motivate a baseline supplied with the same labels.
As an example, we reproduce the released ImageNet-LT code of MetaSAug~\cite{li2021metasaug}.
With the same ten labels per class, cRT $+$ split outperforms MetaSAug on MetaSAug's backbone and on ours (\cref{tab:metasaug}).

\paragraph{Contributions.}
\begin{enumerate}[leftmargin=*,itemsep=1pt,topsep=2pt]
\item \textbf{A label-use audit} of classifier-stage long-tailed recognition (\cref{sec:protocol}): a resource ledger that separates access to the balanced split as shipped from four kinds of use, and a comparison of fourteen mechanisms at their own selected values, ten of them without and with fitting on the split, on our checkpoints and, in part, on released ones.
\item \textbf{The effect of fitting on the split} (\cref{sec:equal,sec:conventional}): fitting on the split yields a larger benefit for cRT than switching among the mechanisms under comparison does.
With the same balanced labels and learning-rate selection, cRT and the refit differ by a few tenths of a point, within class-bootstrap intervals that include zero.
\item \textbf{A label budget and a reporting protocol} (\cref{sec:kcurve,sec:stageone,sec:conclusion}): what $k$ balanced labels per class achieve when used for both fitting and selection.
We also examine how first-stage training uses these labels and propose separate selection-only and split-fitting tracks for benchmarks with a balanced split.
\end{enumerate}
\section{Related Work}
\label{sec:related}

\paragraph{Correction of the classifier.}
Numerous long-tailed methods handle class-prior correction through weights derived from effective sample counts~\cite{cui2019class}, margins that account for the label distribution~\cite{cao2019learning}, or logits adjusted additively~\cite{menon2021logit,ren2020balanced} or multiplicatively~\cite{kim2020adjusting,hasegawa2025multiplicative} within the loss or at prediction time.
\citet{kang2020decoupling} find the ERM representation adequate and the bias concentrated in the classifier.
Their cRT retrains with class-balanced sampling, $\tau$-norm rescales classifier weights by their norms, and LWS learns a per-class scale factor.
All three reduce this bias.
This line is extended by DisAlign~\cite{zhang2021disalign}, MiSLAS~\cite{zhong2021mislas}, Weight Balancing~\cite{alshammari2022weight} and monotonic norm rescaling~\cite{zhang2026why}.
Moreover, standard components, once tuned, compete with specialized alternatives~\cite{shwartzziv2023simplifying}.
Similarly, \citet{sun2025rethinking} find that retraining procedures on a shared representation are stronger than previously reported.
They also propose label over-smoothing (LOS).
The refit and BS-cRT~\cite{terven2026strong} share the warm start from a checkpoint classifier.
However, BS-cRT refits the cosine classifier of a Balanced-Softmax~\cite{ren2020balanced} checkpoint on balanced episodic batches from the long-tailed set, without a held-out split.

\paragraph{Balanced held-out supervision.}
To counter spurious correlations, DFR~\cite{kirichenko2023last} retrains the last layer from scratch on a group-balanced subset of the validation split.
\citet{izmailov2022feature} query the feature content with DFR as a probe.
\citet{labonte2023towards} reserve a portion of the training data for class-balanced last-layer retraining, the refit's mechanism, and lower DFR's annotation requirement.
In addition, \citet{stromberg2025thumb} derive optimal per-class weights for the loss of last-layer retraining, and \citet{hill2025unreasonable} attribute the gains of last-layer retraining mainly to better group balance in the held-out set.
In contrast to DFR, the refit warm-starts its head using the checkpoint's classifier, as SELF~\cite{labonte2023towards} and AFR~\cite{qiu2023simple} do.
Balanced held-out sets have also been used to fit post-hoc corrections~\cite{wei2023distributionally}, including in class-incremental learning~\cite{wu2019large}, to infer example weights~\cite{ren2018learning,shu2019metaweight,jamal2020rethinking} or augmentation covariances~\cite{li2021metasaug}, and to steer training toward non-decomposable metrics~\cite{narasimhan2021training,rangwani2022cost,ramasubramanian2024selmix}.
Notably, among their CIFAR-LT baselines, \citet{shu2019metaweight} list fine-tuning on a balanced meta set of ten images per class, and \citet{wei2023distributionally} list refitting the last layer on a balanced held-out set.
Precedents for accounting for held-out labels appear in semi-supervised learning~\cite{oliver2018realistic}, domain generalization~\cite{gulrajani2021search}, metric learning~\cite{musgrave2020metric}, and group robustness.
In group robustness, result tables~\cite{kirichenko2023last,wei2023distributionally} explicitly mark the methods that also train on validation labels, for instance DFR and SSA~\cite{nam2022spread}.
However, to the best of our knowledge, among the published comparisons that we audited, none trains a head using only the split.
Furthermore, to our knowledge, no comparison across the shipped Places-LT and ImageNet-LT splits extends this accounting to classifier-stage methods.
The 13 audited comparisons (\cref{tab:auditmain}), published from 2020 to 2026, are not a systematic sample of the long-tailed literature.
Twelve come from methods whose checkpoints, code or mechanisms we run.

\begin{table}[t]\centering\footnotesize\setlength{\tabcolsep}{3.5pt}
\caption{\textbf{Audited protocols.}
Use of the official balanced split in the long-tailed comparisons we checked.}
\label{tab:auditmain}
\resizebox{\ifdim\width>\linewidth\linewidth\else\width\fi}{!}{\begin{tabular}{@{}llc@{}}
\toprule
Comparison & Use of the balanced split & \shortstack{Reports a head\\fitted on it alone?} \\
\midrule
Decoupling~\cite{kang2020decoupling} & model selection, $\tau$ of $\tau$-norm & no \\
\citet{jamal2020rethinking} & meta-learned example weights & no \\
DisAlign~\cite{zhang2021disalign} & its bound, re-weight scale sweep & no \\
MetaSAug~\cite{li2021metasaug} & meta-learned covariances & no \\
MiSLAS~\cite{zhong2021mislas} & \emph{not} used & no \\
Weight Balancing~\cite{alshammari2022weight} & hyperparameters, model selection & no \\
BCL~\cite{zhu2022bcl} & model selection & no \\
LIFT~\cite{shi2024lift} & \emph{not} used & no \\
LOS~\cite{sun2025rethinking} & \emph{not} stated & no \\
Prior2Posterior~\cite{bhat2025prior2posterior} & $\alpha$; class prior & no \\
Multiplicative LA~\cite{hasegawa2025multiplicative} & exponent of its adjustment & no \\
SAMN~\cite{zhang2026why} & \emph{not} stated & no \\
BS-cRT~\cite{terven2026strong} & \emph{not} used & no \\
\midrule
This work & \textbf{fitting the classifier} & yes \\
\bottomrule
\end{tabular}}
\end{table}

\paragraph{Synthesis, memorization and representations.}
Oversampling methods~\cite{chawla2002smote,dablain2023deepsmote} and generative models~\cite{han2024ldmlr,shao2024diffult} synthesize examples either in the original input space or in learned spaces.
Feature-space augmentation perturbs each feature along its class's covariance~\cite{wang2019isda}, draws synthetic features of tail classes from training statistics, frequently calibrated with statistics from other classes~\cite{zang2021fasa,vigneswaran2021tailcalib,liu2026risk}, or transfers variation from head classes~\cite{chu2020feature,wang2021rsg,li2024feature}.
Networks memorize rare training examples~\cite{feldman2020memorization,feldman2020what}.
\citet{hill2025unreasonable} find no basis for the view that train-only neural collapse~\cite{papyan2020prevalence,hui2022limitations} explains why a reinitialized head benefits from held-out data.
From the contrastive~\cite{cui2021paco}, multi-expert~\cite{wang2021ride}, and two-branch~\cite{zhou2020bbn} families, we include the released checkpoints of SADE~\cite{zhang2022sade} and BCL~\cite{zhu2022bcl} in this study.
In addition, CLIP~\cite{radford2021clip} fine-tuned through LIFT~\cite{shi2024lift,shi2025lift} serves as a foundation-model representation.
\section{Protocol and Resource Accounting}
\label{sec:protocol}

\subsection{Benchmarks and label access}
\label{sec:benchmarks}
Each of Places-LT (62.5K training images, 365 classes, imbalance ratio $\rho=996$) and ImageNet-LT (115.8K training images, 1000 classes, $\rho=256$) has a 20-image-per-class validation split and a balanced test split~\cite{liu2019large}.
We also build long-tailed variants of CIFAR-10 and CIFAR-100~\cite{krizhevsky2009learning} using the exponential profile~\cite{cui2019class,cao2019learning} at imbalance ratio $\rho\in\{10,50,100\}$.
As \citet{wei2023distributionally} do, we take our split from the CIFAR training images. Ours has 20 images per class for CIFAR-10 and 10 per class for CIFAR-100.
Hereafter, the \emph{balanced split} refers to the shipped validation split along with the CIFAR one.
Every classifier-stage method selects its hyperparameters on the balanced split.
The test split selects the \emph{oracle comparator}, the method without split fitting with the highest test mean.
This oracle selection favors the comparator and is not a deployable selection.
The other descriptive choices made on test are listed in \cref{app:hparams} (S: supplementary material).

On CIFAR, we train a ResNet-32~\cite{he2016deep} for 200 epochs, as in~\cite{cao2019learning}.
On Places-LT, we train the final block of a ResNet-152~\cite{liu2019large,kang2020decoupling} pretrained on ImageNet~\cite{deng2009imagenet} for 30 epochs, as in~\cite{zhang2021disalign}.
On ImageNet-LT, we train a ResNeXt-50~\cite{xie2017aggregated} model from scratch for 90 epochs, as in~\cite{kang2020decoupling}.
Our ImageNet-LT ERM baseline reaches $47.1$, against $43.1$ to $45.5$ for the 90-epoch reproductions~\cite{hong2021lade,tang2020long,zhang2023deep} and $44.4$ for Kang \etal's released checkpoint.
By contrast, our Places-LT baseline is $1.2$ points weaker than Kang \etal's (\cref{app:reproduction}).
Our absolute scores are therefore not comparable with reported values.
Thus, we repeat the large-scale comparison on checkpoints released by the methods' authors (\cref{tab:released,tab:decoupling}).

\subsection{Comparison arms with resource accounting}
\label{sec:arms}
\begin{table}[t]
\centering\scriptsize\setlength{\tabcolsep}{1.6pt}
\caption{\textbf{Resource ledger at scale.}
\emph{LT}: long-tailed training labels used at the classifier stage.
\emph{Selects} and \emph{Fits}: how each arm uses the balanced split; \emph{rate}: learning rate.
\emph{epoch}: released checkpoints may select their epoch on the split or on test (\cref{app:auditlit}); our ERM remains fixed to its last epoch.
\emph{Steps}: SGD steps per run on Places-LT / ImageNet-LT; under the divider, additions to the first stage.}
\label{tab:ledger}
\resizebox{\ifdim\width>\linewidth\linewidth\else\width\fi}{!}{\begin{tabular}{@{}lllll@{}}
\toprule
Arm & LT & Selects & Fits & Steps \\
\midrule
ERM / released & stage 1 & --\,/\,epoch & -- & -- \\
Closed form (4 methods) & counts\,/\,images & $\tau$\,/\,$\alpha$\,/\,$\gamma$ & -- & closed form \\
Retraining (8 methods) & all & rate (LOS: $+$1 param) & -- & 1,230 / 2,270 \\
FeatGauss, TailCalib & all\,+\,synth. & rate\,$+$1\,/\,$+$3 params & -- & 1,230 / 2,270 \\
ten methods $+$ split & all & rate, two-fold & all labels & 1,230 / 2,270 \\
Refit on split & via init & rate, two-fold & all labels & 450 / 1,200 \\
\midrule
Split at stage 1 & counts\,/\,all & $\tau$ / rate transf. & stage 1 & $+$12\,/\,17\% \\
Step-matched control & stage 1 & rate, two-fold & all labels & $+$12\,/\,17\% \\
\bottomrule
\end{tabular}}
\end{table}

\begin{figure*}[t]
\centering
\includegraphics[width=\textwidth]{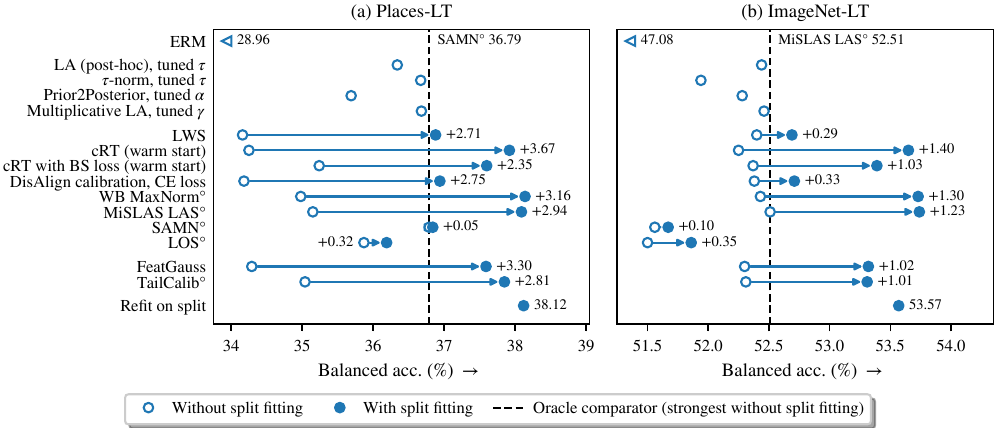}
\caption{\textbf{Balanced accuracy at scale, with and without fitting on the split.}
Mean over five seeds; signed numbers give the \emph{gain}, the per-seed paired difference.
All methods select a learning rate or closed-form parameter on the split, two-fold within it when they also fit on it.
Closed-form methods are not fitted on the split, and ERM lies off the scale.
Name qualifiers and $^\circ$ mark adaptations to the shared routine.
Exact values: \cref{tab:groupsown,tab:largevalues} (Supp. Material).}
\label{tab:large}
\end{figure*}

\Cref{fig:protocols,tab:ledger} show how the long-tailed set and the split enter each arm.
Among the split's four uses, the conventional protocol allows only selection: methods fit on the long-tailed set and select their hyperparameters on the split.
In contrast, the \emph{refit} is a linear head trained using cross-entropy on features of the balanced split, as in last-layer retraining~\cite{kirichenko2023last}.
It fits the weights $W$ and the bias $b$ on its fitting set of features $z_i$ with labels $y_i$, $i=1,\dots,n$, under the objective
\begin{equation}
\mathcal{L}(W,b)=\frac{1}{n}\sum_{i=1}^{n}\ell(Wz_i+b,y_i)+\frac{\omega}{2}\big(\lVert W\rVert_F^2+\lVert b\rVert_2^2\big),
\label{eq:refit}
\end{equation}
with the cross-entropy $\ell$ and the weight decay $\omega=2\times10^{-4}$ on weights and bias alike.
It is warm-started from the classifier stored in the checkpoint: for our checkpoints, the first-stage classifier, and for released ones, the released classifier to which it is compared.
This training phase runs for a fixed 30-epoch budget with SGD.
The reported head is thus an SGD iterate, not the minimizer of \cref{eq:refit}.
The learning rate (\emph{rate} for short) is selected via two-fold cross-validation within the split.
The head is then refitted on the full split.
During classifier fitting, the refit thus does not revisit the long-tailed images.
From those images, it receives only the frozen representation and the checkpoint classifier used for its initialization.
For \emph{equal supervision}, ten methods fit on the long-tailed set and the split.
Each split image joins the retraining pool as unaugmented features, weighted like one long-tailed image of its class.
The step budget remains unchanged.
Thus, equal supervision matches the labels and their per-image weights, but not the frequency with which each method samples from the split (\cref{tab:exposure}).
Finally, in the \emph{split at stage 1}, the split supplies representation-fitting data.
In this arm, ERM trains on the long-tailed set with the split appended, followed by post-hoc LA or cRT.
Since no balanced labels remain to be held out, LA's $\tau$ and cRT's learning rate are those selected on the split for the ERM checkpoint trained without it.
For comparison, the \emph{step-matched control} trains ERM on the long-tailed set alone for as many SGD steps, followed by the refit.

\begin{table}[t]\centering\footnotesize\setlength{\tabcolsep}{3.5pt}
\caption{\textbf{Draw frequency of the split.}
For each sampler at scale whose pool contains the split, the quantities are computed from the samplers' weighting rules, the class counts, and the runs' step budgets.
Share: the split's share of all draws of a run, in percent.}
\label{tab:exposure}
\resizebox{\ifdim\width>\linewidth\linewidth\else\width\fi}{!}{\begin{tabular}{@{}lcc@{}}
\toprule
Sampler & Places-LT & ImageNet-LT \\
\midrule
Class-balanced (cRT, LWS, DisAlign cal., & 28.9 & 26.9 \\
\quad WB MaxNorm, MiSLAS LAS) & & \\
Instance-balanced (cRT BS loss, SAMN, LOS) & 10.5 & 14.7 \\
Generators, matched weight & 14.5 & 13.5 \\
\quad (FeatGauss, TailCalib) & & \\
Refit on split & 100.0 & 100.0 \\
\bottomrule
\end{tabular}
}
\end{table}

\subsection{Classifier-stage methods and fitting budgets}
\label{sec:methods}
For each benchmark and seed, every method acts on one shared ERM checkpoint.
The four closed-form methods are post-hoc logit adjustment, $\tau$-norm, Prior2Posterior~\cite{bhat2025prior2posterior}, and multiplicative LA~\cite{hasegawa2025multiplicative}.
Each of them tunes a single parameter on the split.
The retraining methods are LWS, plain cRT, cRT that swaps balanced sampling for the Balanced Softmax loss~\cite{ren2020balanced} (\emph{cRT with BS loss}), DisAlign's calibration function, MiSLAS's label-aware smoothing stage (\emph{MiSLAS LAS}), Weight Balancing's MaxNorm constraint (\emph{WB MaxNorm}), SAMN~\cite{zhang2026why}, and LOS~\cite{sun2025rethinking}.
Both cRT variants warm-start from the first-stage classifier.
For the two generators, TailCalib and FeatGauss, the retraining data consist of the long-tailed features and synthetic tail features.
TailCalib~\cite{vigneswaran2021tailcalib} calibrates a Gaussian per instance from the classes nearest to that instance, whereas FeatGauss samples the synthetic tail features using FASA's per-class Gaussian~\cite{zang2021fasa}.
The supplementary material defines each method as implemented (\cref{app:methods}).

All retraining methods and generators share one routine: ten epochs of SGD with a step count that does not depend on how many samples each method contributes (\cref{app:bounds}).
Each method selects its learning rate as in the refit's procedure.
Without split fitting, accuracy on the split selects the rate.
With split fitting, selection is two-fold within the split.
That is, half the images from each class are pooled, and the remaining images score the run.
Each method is then trained on the whole split at the selected rate.
Because of this shared routine, the method names denote classifier-stage mechanisms, not published recipes.
Accordingly, the comparisons rank these mechanisms.

\subsection{Selection and statistics}
\label{sec:stats}
Balanced accuracy on the balanced test split is the primary metric, and every main comparison on our checkpoints uses five seeds.
For the main comparisons, we report two $95\%$ intervals of the paired mean difference (supplementary \cref{tab:boot}).
The $t$-interval captures the variation across seeds, with the test classes and, at scale, the shipped split held fixed.
The class bootstrap resamples seeds and test classes together, treating the classes as a draw from a broader population. Its intervals are up to $23.8$ times wider.
We report uncorrected $p$ and intervals. Under Holm correction~\cite{holm1979simple} of the $16$ paired primary tests (\cref{tab:holm}), $13$ of the $15$ with $p\le0.05$ remain significant.
Intervals and $p$ for comparisons with the oracle comparator do not account for its selection on test, which favors it.

\section{Evaluation}
\label{sec:budget}

We first test whether cRT gains more from split fitting than from switching mechanisms.
To separate the labels from the procedure, we then pass the refit's labels and selection to cRT.
Finally, we ask how many labels are needed, whether the first stage is the better place to spend them, and what the refit depends on.

\subsection{Fitting on the split against switching methods}
\label{sec:equal}
Plain cRT gains more from being fitted on the split than from adopting any compared method without such fitting (\cref{tab:large}).
Specifically, cRT receives $3.67$ and $1.40$ points from the split at its own selected rate.
The class-bootstrap intervals are $[+2.79, +4.61]$ and $[+1.05, +1.75]$ (\cref{tab:boot}).
In comparison, the oracle comparator, composed of SAMN for Places-LT and MiSLAS LAS for ImageNet-LT, is $2.54$ and $0.26$ points ahead of cRT.
As a result, cRT $+$ split is $+1.13$ and $+1.14$ points ahead of the comparator.
The class-bootstrap intervals are $[+0.33, +1.97]$ and $[+0.85, +1.43]$.
Similarly, with the frozen DINOv2 ViT-B/14 features~\cite{oquab2024dinov2,dosovitskiy2021vit}, the gain from the split on plain cRT is $3.6$ and $2.1$ points (\cref{tab:frozen}).
Furthermore, at the untuned shared rate $0.1$, cRT rises from $33.2$ and $51.1$ to $37.2$ and $53.3$ when given the split, whereas the strongest other method at this rate reaches $35.0$ and $52.4$ without it (\cref{tab:largefull}).

\begin{table}[t]
\centering\footnotesize\setlength{\tabcolsep}{3.5pt}
\caption{\textbf{Frozen DINOv2 ViT-B/14 features.}
Mean $\pm$ std over five seeds; bold: best per column.
DINOv2's label-free pretraining data include the ImageNet-1k training images~\cite{oquab2024dinov2}, from which ImageNet-LT is drawn, so the ImageNet-LT column does not isolate a representation trained on long-tailed data.}
\label{tab:frozen}
\begin{tabular}{lcc}
\toprule
Method & Places-LT & ImageNet-LT \\
\midrule
ERM linear probe & 35.59{\scriptsize$\pm$0.02} & 74.06{\scriptsize$\pm$0.04} \\
\midrule
LA, tuned $\tau$ & 43.75{\scriptsize$\pm$0.02} & 78.80{\scriptsize$\pm$0.02} \\
$\tau$-norm, tuned $\tau$ & 43.68{\scriptsize$\pm$0.07} & 78.04{\scriptsize$\pm$0.02} \\
cRT & 40.84{\scriptsize$\pm$0.24} & 77.11{\scriptsize$\pm$0.04} \\
SAMN & 42.06{\scriptsize$\pm$0.07} & 77.35{\scriptsize$\pm$0.07} \\
\midrule
cRT $+$ split & \textbf{44.46}{\scriptsize$\pm$0.04} & \textbf{79.26}{\scriptsize$\pm$0.04} \\
SAMN $+$ split & 42.08{\scriptsize$\pm$0.06} & 77.90{\scriptsize$\pm$0.06} \\
\midrule
Refit on split & 44.21{\scriptsize$\pm$0.05} & 79.10{\scriptsize$\pm$0.07} \\
\bottomrule
\end{tabular}
\end{table}

\begin{table}[t]
\centering\footnotesize\setlength{\tabcolsep}{3.5pt}
\caption{\textbf{Balanced accuracy at scale with the shared rate.}
Mean $\pm$ std over five seeds.
Every retraining method applies the shared routine at $0.1$, except in the last block, where the rate is selected two-fold within the split.
Because ERM, the closed-form methods, SAMN and LOS do not use the shared rate, these methods are in \cref{tab:large}.}
\label{tab:largefull}
\resizebox{\linewidth}{!}{\begin{tabular}{@{}lcc@{}}
\toprule
Method & Places-LT & ImageNet-LT \\
& 365 classes, $\rho$=996 & 1000 classes, $\rho$=256 \\
\midrule
cRT & 33.2{\scriptsize$\pm$0.2} & 51.1{\scriptsize$\pm$0.2} \\
Strongest other & 35.0{\scriptsize$\pm$0.2} (TailCalib) & 52.4{\scriptsize$\pm$0.1} (LWS) \\
\midrule
\multicolumn{3}{l}{\emph{Equal supervision: given the split}} \\
cRT $+$ split & 37.2{\scriptsize$\pm$0.2} & 53.3{\scriptsize$\pm$0.2} \\
Strongest other $+$ split & 38.0{\scriptsize$\pm$0.2} (TailCalib) & 53.6{\scriptsize$\pm$0.1} (WB MaxNorm) \\
\midrule
\multicolumn{3}{l}{\emph{With the refit's two-fold rate selection inside the split}} \\
cRT $+$ split & 37.9{\scriptsize$\pm$0.1} & 53.6{\scriptsize$\pm$0.1} \\
Refit on split & 38.1{\scriptsize$\pm$0.2} & 53.6{\scriptsize$\pm$0.1} \\
\bottomrule
\end{tabular}
}
\end{table}

\paragraph{Differences in gain between methods.}
In this comparison, the methods that modify the classifier least make the smallest gains.
For instance, with the classifier weights kept unchanged, LWS fits per-class scales and DisAlign calibration fits scales plus offsets.
On ImageNet-LT, these two methods add $0.29$ and $0.33$ points, whereas six of the methods that retrain the whole head add $1.01$ to $1.40$ points.
Likewise, at its selected rate of $0.001$, LOS adds only $0.35$ points on ImageNet-LT (\cref{tab:large}).
SAMN, which selects rates from $10^{-5}$ to $10^{-3}$ and remains near its frequency-based initialization, gains $0.05$ and $0.10$ points from split fitting.
Consequently, on Places-LT, SAMN falls from among the strongest methods without the split to $1.1$ points behind cRT with it.
Note that the methods differ in how much they change the classifier and in their selected rates, sampling, augmentation, and the frequency with which they sample images from the split (\cref{tab:exposure}).

\begin{table}[t]
\centering\footnotesize\setlength{\tabcolsep}{3.5pt}
\caption{\textbf{Per-group accuracy: the destination of the split's gain.}
Test accuracy on our ResNet-152 and ResNeXt-50 checkpoints of \cref{tab:large}, over all classes (All) and on the Many, Medium, and Few classes (more than 100, 20 to 100, and fewer than 20 training images), with and without fitting on the split, mean over five seeds.
$^\circ$: adapted to the shared routine.}
\label{tab:groupsown}
\resizebox{\ifdim\width>\linewidth\linewidth\else\width\fi}{!}{\begin{tabular}{lcccc@{\hspace{4\tabcolsep}}cccc}
\toprule
& \multicolumn{4}{c}{Places-LT} & \multicolumn{4}{c}{ImageNet-LT} \\
\cmidrule(lr){2-5}\cmidrule(lr){6-9}
Method & All & Many & Med. & Few & All & Many & Med. & Few \\
\midrule
LA (post-hoc), tuned $\tau$ & 36.34 & 39.2 & 35.3 & 33.4 & 52.44 & 62.5 & 49.9 & 32.7 \\
\midrule
cRT & 34.25 & 43.3 & 31.6 & 23.6 & 52.25 & 63.7 & 48.9 & 31.5 \\
cRT $+$ split & 37.92 & 40.0 & 36.4 & 37.6 & 53.65 & 61.9 & 50.4 & 41.6 \\
LWS & 34.16 & 43.4 & 31.4 & 23.5 & 52.40 & 63.2 & 49.2 & 33.1 \\
LWS $+$ split & 36.88 & 40.7 & 35.4 & 33.4 & 52.69 & 62.0 & 50.0 & 35.8 \\
SAMN$^{\circ}$ & 36.79 & 36.0 & 37.6 & 36.2 & 51.56 & 58.2 & 50.4 & 36.8 \\
SAMN $+$ split$^{\circ}$ & 36.84 & 36.0 & 37.8 & 36.3 & 51.67 & 59.0 & 50.0 & 36.8 \\
\midrule
Refit on split & 38.12 & 40.0 & 38.1 & 34.6 & 53.57 & 61.4 & 51.0 & 40.1 \\
\bottomrule
\end{tabular}
}
\end{table}

\begin{figure*}[t]
\centering
\includegraphics[width=0.86\textwidth]{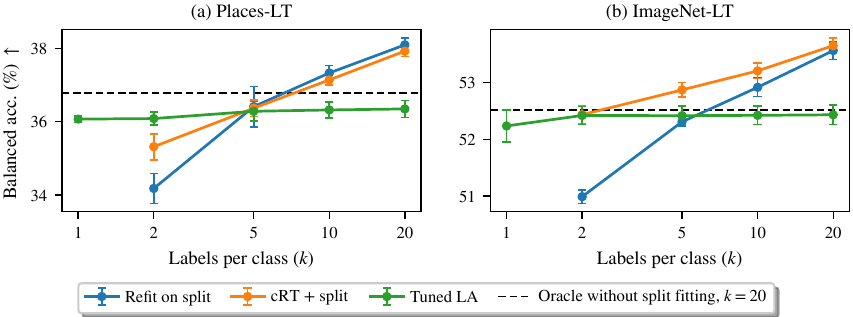}
\caption{\textbf{Label budget.}
Balanced accuracy for the refit, cRT $+$ split, and tuned LA when the $k$ per-class images are each method's only balanced labels for both fitting and selection.
Rates are selected two-fold within the $k$ images.
Since $k=1$ permits no such selection, only tuned LA is shown there.
Dashed: the oracle comparator (the strongest method without split fitting, selected on test), using all 20 labels per class.
Error bars: $\pm$ std over five seeds.}
\label{fig:kcurve}
\end{figure*}

\paragraph{The accuracy gain from the split is mainly in the Few classes.}
Compared with plain cRT without fitting on the split, plain cRT with it gains $+14.0$ and $+10.0$ points on the Few classes and $+4.8$ and $+1.5$ points on the Medium classes.
On the Many classes, however, this comes at a cost of $-3.3$ and $-1.8$ points (\cref{tab:groupsown}).
By contrast, SAMN's class-count-dependent norms already favor the tail without the split, and SAMN moves by under one point per group.

\paragraph{The representation outweighs both factors.}
On frozen DINOv2 features, each method of \cref{tab:frozen} scores about $5$ to $7$ and $25$ to $27$ points higher than on our checkpoints (\cref{tab:large}).

\subsection{Label-matched procedures}
\label{sec:conventional}

\begin{table}[t]
\centering\footnotesize\setlength{\tabcolsep}{3.5pt}
\caption{\textbf{Released checkpoints.}
Balanced test accuracy of each released classifier, of the refit on the split, of the refit that keeps the type of the released head (\emph{Head kept}; \cref{app:constrained}), and of cRT $+$ split (\cref{tab:exteq}).
$\Delta$: head-kept refit minus released classifier; --: not run.
$^\ast$Folded-in scales; $^\dagger$cosine head; $^\ddagger$concatenated experts.}
\label{tab:released}
\resizebox{\ifdim\width>\linewidth\linewidth\else\width\fi}{!}{\begin{tabular}{lccccc}
\toprule
Released checkpoint & Classifier & Refit & Head kept & $\Delta$ & cRT $+$ split \\
\midrule
\multicolumn{6}{l}{\emph{Places-LT}} \\
Decoupling CE & 30.1 & 39.0 & 39.0 & $+8.9$ & 38.9 \\
Decoupling cRT & 36.8 & 38.5 & 38.5 & $+1.7$ & -- \\
Decoupling LWS$^{\ast}$ & 37.5 & 39.2 & 37.7 & $+0.2$ & -- \\
MiSLAS$^{\ast}$ & 40.4 & 42.2 & 42.2 & $+1.8$ & 42.1 \\
\midrule
\multicolumn{6}{l}{\emph{ImageNet-LT}} \\
Decoupling CE & 44.4 & 51.3 & 51.3 & $+6.9$ & 51.4 \\
Decoupling cRT & 49.6 & 50.9 & 50.9 & $+1.3$ & -- \\
Decoupling LWS$^{\ast}$ & 49.9 & 51.1 & 50.1 & $+0.2$ & -- \\
MiSLAS$^{\ast}$ & 52.7 & 53.6 & 53.6 & $+0.9$ & 53.6 \\
SADE$^{\dagger\ddagger}$ & 59.0 & 59.8 & 59.8 & $+0.8$ & 59.8 \\
BCL$^{\dagger}$ & 57.8 & 58.9 & 58.9 & $+1.1$ & 59.1 \\
\bottomrule
\end{tabular}
}
\end{table}

In the conventional comparison, the refit trained on the split leads the oracle comparator by $+1.34$ and $+1.06$ points, with class-bootstrap intervals $[+0.52, +2.16]$ and $[+0.70, +1.42]$ (\cref{tab:large,tab:boot}).
Similarly, the refit that keeps each head's type leads the eight released classifiers from MiSLAS, Decoupling cRT and LWS, SADE, and BCL by $0.2$ to $1.8$ points, least over Decoupling LWS with only its scales refitted (\cref{tab:released}).
Furthermore, on one released cross-entropy checkpoint per benchmark of \citet{kang2020decoupling}, the refit leads the strongest of the ten methods evaluated there, each under its own selection, by $1.1$ and $1.2$ points (\cref{tab:decoupling}).
However, label use in these comparisons is unequal by design (\cref{tab:ledger}).
At the shared rate $0.1$, the refit reaches $35.8$ and $50.1$ on our checkpoints (three seeds), below the oracle comparator (\cref{tab:large}) on both benchmarks.
The refit's lead therefore depends on its rate selection.

When cRT is instead given the refit's labels, including the split, and the same rate-selection procedure, it nearly matches the refit.
Both always select the rate $0.01$ (\cref{tab:hparams}).
The refit minus cRT $+$ split amounts to $0.20$ points on Places-LT and $-0.08$ on ImageNet-LT (\cref{tab:boot}).
The $t$-intervals, $[0.13, 0.27]$ and $[-0.16, -0.005]$, exclude zero: on these test classes, the seeds resolve both small differences, with the refit ahead on Places-LT and cRT $+$ split ahead on ImageNet-LT.
In contrast, the class-bootstrap intervals, $[-0.25, +0.65]$ and $[-0.29, +0.12]$, cover zero on both benchmarks.
However, neither analysis establishes equivalence.
On DINOv2 features, cRT $+$ split leads the refit by $0.25$ and $0.15$ points, with class-bootstrap intervals that include zero (\cref{tab:frozen,tab:boot}).
Across the six released checkpoints, at most $0.17$ points separate the two (\cref{tab:exteq}).
Across the eight Balanced-Softmax checkpoints from our BS-cRT training~\cite{terven2026strong}, the gap never exceeds $0.32$ points (\cref{tab:bscrt}).
At $\rho=100$ on CIFAR, however, the refit is the weaker label-matched procedure.
On the 20 and 10 split images per class, the refit's fixed budget stays between 30 and 60 SGD steps.
On CIFAR-10-LT and CIFAR-100-LT, four and two methods without split fitting lead the refit, and cRT $+$ split leads it by $1.26$ and $0.99$ points (\cref{tab:main}).
In summary, with label use and selection matched, cRT $+$ split performs comparably to the refit on the evaluated Places-LT and ImageNet-LT checkpoints and leads it on CIFAR.

\begin{table}[t]\centering\footnotesize\setlength{\tabcolsep}{3.5pt}
\caption{\textbf{Kang \etal's cross-entropy checkpoints.}
The cross-entropy checkpoints provided by \citet{kang2020decoupling}, one per benchmark, underlie this table, which names the best method without the split under its own selection, the best method with the split at the shared rate, and the refit, as well as the cRT and LWS models released by Kang \etal{} (\cref{app:released}).}
\label{tab:decoupling}
\resizebox{\linewidth}{!}{\begin{tabular}{lcc}
\toprule
Method & Places-LT & ImageNet-LT \\
\midrule
Released classifier (Kang \etal) & 30.1 & 44.4 \\
Strongest without the split, own selection & 37.9 (tuned LA) & 50.1 (MiSLAS LAS) \\
Strongest with the split, rate $0.1$ & 38.9 (TailCalib) & 51.2 (cRT with BS loss) \\
Refit on split & 39.0 & 51.3 \\
Kang \etal's released cRT / LWS & 36.8 / 37.5 & 49.6 / 49.9 \\
\bottomrule
\end{tabular}
}
\end{table}

\subsection{How many balanced labels}
\label{sec:kcurve}
Under a \emph{strict label budget}, in which the same $k$ labels in each class must cover both fitting and selection, the dependence of tuned LA on $k$ remains small.
With a single label for each class, tuned LA reaches $36.1$ and $52.2$, and with all 20 labels, it reaches $36.3$ and $52.4$ (\cref{fig:kcurve}).
By contrast, the fitted methods need more labels before they take the lead (\cref{tab:e1}).
Executing each fit of the refit for the same number of steps as a fit at $k=20$ does not move its crossing earlier (\cref{app:kcurve}).
On Places-LT, at two labels per class, tuned LA is ahead of the two fitted methods.
From $k=5$ onward, however, cRT $+$ split and the refit overtake tuned LA, and the class bootstrap resolves those leads from $k=10$.
On ImageNet-LT, cRT $+$ split, which also trains on the long-tailed set, does not trail tuned LA at any $k\ge2$, and the class bootstrap resolves its lead from $k=5$.
In contrast, the refit leads tuned LA only from $k=10$.
The methods that meta-learn on the split~\cite{jamal2020rethinking,li2021metasaug} use ten labels per class.
At this budget, cRT $+$ split is $+2.9$ and $+1.0$ points ahead of cRT without the split.

\begin{table}[t]\centering\footnotesize\setlength{\tabcolsep}{3.5pt}
\caption{\textbf{MetaSAug and baselines under balanced-label budgets.}
Balanced test accuracy, mean $\pm$ std over three seeds (left) and five seeds (right).
cRT $+$ split, the refit and tuned LA use the same ten images per class for fitting and selection.
\emph{Without meta step} and \emph{Refreshed meta batch}: change in MetaSAug's accuracy under these two modifications (\cref{app:kcurve}).}
\label{tab:metasaug}
\resizebox{\ifdim\width>\linewidth\linewidth\else\width\fi}{!}{\begin{tabular}{lcc}
\toprule
Method & Kang \etal's ResNet-50 & Ours (ImageNet-LT) \\
\midrule
MetaSAug & 47.57{\scriptsize$\pm$0.01} & 52.22{\scriptsize$\pm$0.17} \\
Without meta step & $+0.00$ & $+0.00$ \\
Refreshed meta batch
                     & $+0.00$ & $+0.00$ \\ \midrule
cRT & 47.63{\scriptsize$\pm$0.04} & 52.25{\scriptsize$\pm$0.15} \\
cRT $+$ split & 48.48{\scriptsize$\pm$0.03} & 53.15{\scriptsize$\pm$0.13} \\
Refit & 47.92{\scriptsize$\pm$0.01} & 52.87{\scriptsize$\pm$0.19} \\
Tuned LA & 47.44{\scriptsize$\pm$0.00} & 52.42{\scriptsize$\pm$0.16} \\
\bottomrule
\end{tabular}
}
\end{table}

\paragraph{MetaSAug and label-matched baselines.}
In the code MetaSAug released for ImageNet-LT, a linear classifier is trained on frozen features extracted by the ResNet-50 from \citet{kang2020decoupling}.
The covariance of the feature augmentation is meta-learned from ten images per class within the split.
Balanced test accuracy is $47.57$, while the MetaSAug paper~\cite{li2021metasaug} reports $47.39$ (\cref{tab:metasaug}).
Within this code, the meta batch is one fixed set of $256$ meta images.
Omitting the meta step, or using a new meta batch for each step, leaves the accuracy unchanged.
By comparison, using an identical set of ten per-class labels, cRT $+$ split reaches $48.48$ on these same features, $+0.91$ points above MetaSAug.
Likewise, on our checkpoints, with the strict label budget drawn at $k=10$, cRT $+$ split leads MetaSAug by $+0.93$ points $[+0.79, +1.08]$.

\subsection{The split at the first stage}
\label{sec:stageone}

\begin{table}[t]
\centering\footnotesize\setlength{\tabcolsep}{3.5pt}
\caption{\textbf{The split at stage 1.}
Balanced accuracy, mean $\pm$ std over five seeds: the refit on the ERM checkpoint and on the step-matched control, and ERM trained with the split appended, followed by LA or cRT at the transferred $\tau$ or rate.
Below: paired differences with $95\%$ $t$-intervals over seeds (\cref{app:stageone}).}
\label{tab:stageonemain}
\resizebox{\linewidth}{!}{\begin{tabular}{lcc}
\toprule
& Places-LT & ImageNet-LT \\
\midrule
Refit, ERM checkpoint & 38.1{\scriptsize$\pm$0.2} & 53.6{\scriptsize$\pm$0.1} \\
Refit, step-matched control & 37.6{\scriptsize$\pm$0.1} & 53.7{\scriptsize$\pm$0.3} \\
Split at stage 1, $+$ LA & 39.0{\scriptsize$\pm$0.1} & 56.8{\scriptsize$\pm$0.2} \\
Split at stage 1, $+$ cRT & 37.1{\scriptsize$\pm$0.1} & 56.3{\scriptsize$\pm$0.2} \\
\midrule
$+$ LA $-$ refit & $+0.87$ $[+0.55, +1.19]$ & $+3.22$ $[+2.89, +3.54]$ \\
$+$ cRT $-$ refit & $-0.99$ $[-1.36, -0.62]$ & $+2.78$ $[+2.50, +3.06]$ \\
$+$ LA $-$ control's refit & $+1.34$ $[+1.09, +1.60]$ & $+3.11$ $[+2.80, +3.41]$ \\
$+$ cRT $-$ control's refit & $-0.52$ $[-0.84, -0.19]$ & $+2.67$ $[+2.36, +2.97]$ \\
\bottomrule
\end{tabular}
}
\end{table}

ImageNet-LT benefits when the split is used as first-stage training data instead, with either LA or cRT (\cref{tab:stageonemain}).
On ImageNet-LT, subtracting the refit from the split at stage 1 yields $+3.22$ points using LA and $+2.78$ using cRT.
Subtracting the refit on the step-matched control instead yields $+3.11$ and $+2.67$ points.
For Places-LT, whose backbone is fine-tuned from an ImageNet-pretrained network, the classifier-stage method instead determines the sign: $+0.87$ with LA and $-0.99$ with cRT.
However, the control matches the SGD steps but not the distinct images, and the added images bring the first-stage imbalance ratio down to $200$ and $52$.
Hence, this comparison does not distinguish between the split's balance and its size.

\subsection{Dependencies of the refit}
\label{sec:decides}

\paragraph{Refitting the weights is more important than refitting the offsets.}
With the weights frozen, the logit offsets fitted for each class on the split are $+0.22$ and $+0.04$ points away from tuned LA.
By contrast, updating the weights raises the offsets' balanced accuracy by $1.6$ and $1.1$ points (\cref{app:offsets}).

\paragraph{Under its fixed budget, the refit depends on its warm start.}
For a randomly initialized refit, the changes are $-4.8$ and $-4.3$ points for CIFAR-100-LT ($\rho=100$) and ImageNet-LT, and $-0.7$ for Places-LT.
In contrast, the changes for CIFAR-10-LT ($\rho=50$ and $100$) are $+0.6$ and $+1.2$ points (\cref{app:coldstart}).
A model optimized to the objective's minimum is independent of its initialization because weight decay applied to the weights and biases makes the objective strongly convex.
At scale, however, that minimum retains less than half of the improvement that the refit achieves over the checkpoint's classifier.
In contrast, a fit that applies an L2 pull directed at that classifier (L2-SP~\cite{li2018explicit}) performs roughly as well as the refit when its strength is selected within the split (\cref{tab:convexmain}).
The penalty's strength accounts for most of the gap on Places-LT, where a plain L2 penalty with the same selection achieves $37.7$, close to L2-SP's $37.9$.
On ImageNet-LT, the same penalty instead reaches only $50.5$ compared with $53.5$.
Thus, the pull toward the checkpoint's classifier matters on ImageNet-LT.

\begin{table}[t]\centering\footnotesize\setlength{\tabcolsep}{3.5pt}
\caption{\textbf{The refit against its objective's minimizer.}
Balanced accuracy at scale, mean over five seeds.
\emph{Checkpoint}: the checkpoint's classifier; \emph{Refit}: the SGD iterate of \cref{eq:refit}; \emph{Solved}: its minimizer; \emph{L2}: its minimizer with the weight-decay strength selected two-fold within the split; \emph{L2-SP}: the minimizer of the anchored objective.}
\label{tab:convexmain}
\resizebox{\ifdim\width>\linewidth\linewidth\else\width\fi}{!}{\begin{tabular}{lccccc}
\toprule
Benchmark & Checkpoint & Refit & Solved & L2 & L2-SP \\
\midrule
Places-LT & 29.0 & 38.1 & 32.8 & 37.7 & 37.9 \\
ImageNet-LT & 47.1 & 53.6 & 47.4 & 50.5 & 53.5 \\
\bottomrule
\end{tabular}
}
\end{table}

\paragraph{The refit's lead shrinks or reverses on foundation-model features.}
With frozen DINOv2 features, the refit outperforms the strongest of four methods without the split by $0.47$ and $0.30$ points (\cref{tab:frozen}).
In mostly single runs on CLIP ViT-B/16, the refit leads the strongest among three compared heads by $0.3$ and $0.2$ points in the LIFT setting and trails the strongest by $1.6$ and $1.1$ in the zero-shot setting (\cref{app:clip}).

\section{Limitations}
\label{sec:limitations}

Class count, split share and backbone vary together across the benchmarks.
Moreover, our results for each benchmark are based on a single training recipe.
In addition, the methods compared here are classifier-stage mechanisms within a single retraining routine, rather than their published recipes.
Finally, we exclude iNaturalist 2018~\cite{vanhorn2018inaturalist}, because long-tailed comparisons on it test on the validation set of three images per class~\cite{jamal2020rethinking}.
Hence, a split for fitting would need to be taken from its training images.

\section{Conclusion}
\label{sec:conclusion}

For the evaluated Places-LT and ImageNet-LT checkpoints, fitting the classifier on the shipped balanced split improves plain cRT more than switching among the fourteen mechanisms compared does.
Moreover, once label use and rate selection are matched, cRT and a refit of the checkpoint's classifier on the split alone differ by a few tenths of a point.
Comparisons mixing split-fitting and selection-only methods can therefore conflate classifier-stage mechanisms with their balanced-label use.
Since no audited comparison uses the split alone to fit a head, these findings support a reporting protocol.

Specifically, we recommend that benchmarks shipping this kind of split specify two tracks.
The \emph{selection-only} track fits nothing on the split and uses it only to select hyperparameters and checkpoints.
On the \emph{split-fitting} track, methods may fit calibration, meta-learning, classifier or representation parameters on the split.
There, either cRT $+$ split or the refit serves as a label-matched reference.
Since no labels remain held out, hyperparameters are selected through cross-validation within the split.
Every fitted quantity stays in the fold where it was fitted.
In either case, such an evaluation should specify which of those possible uses each method adopts for the split, along with the number of labels per class, its per-image weight and the selection used.
Furthermore, it should compare meta-learning methods that use the split with baselines that receive the same labels.
Comparisons should also report SGD steps, augmentation, and the use of the long-tailed set, since a common track does not equalize these factors.

\section*{LLM Usage Statement}
We used Claude Opus (Anthropic) and OpenAI GPT-6 to generate reviewer-style feedback.
Claude Opus and Claude Fable were used to assist in the following tasks: writing and editing text; related work and citations; code and implementation; experiments: design, execution, analysis of results; figures, diagrams, visual material.
We take full responsibility for all content.

{
    \small
    \bibliographystyle{ieeenat_fullname}
    \bibliography{references}

\begin{thebibliography}{73}
\providecommand{\natexlab}[1]{#1}
\providecommand{\url}[1]{\texttt{#1}}
\expandafter\ifx\csname urlstyle\endcsname\relax
  \providecommand{\doi}[1]{doi: #1}\else
  \providecommand{\doi}{doi: \begingroup \urlstyle{rm}\Url}\fi

\bibitem[Alshammari et~al.(2022)Alshammari, Wang, Ramanan, and
  Kong]{alshammari2022weight}
Shaden Alshammari, Yu-Xiong Wang, Deva Ramanan, and Shu Kong.
\newblock Long-tailed recognition via weight balancing.
\newblock In \emph{IEEE/CVF Conference on Computer Vision and Pattern
  Recognition (CVPR)}, pages 6897--6907, 2022.

\bibitem[Bhat et~al.(2025)Bhat, More, Soni, and
  Agrawal]{bhat2025prior2posterior}
S.~Divakar Bhat, Amit More, Mudit Soni, and Surbhi Agrawal.
\newblock {Prior2Posterior}: Model prior correction for long-tailed learning.
\newblock In \emph{IEEE/CVF Winter Conference on Applications of Computer
  Vision (WACV)}, pages 1289--1298, 2025.

\bibitem[Cao et~al.(2019)Cao, Wei, Gaidon, Arechiga, and Ma]{cao2019learning}
Kaidi Cao, Colin Wei, Adrien Gaidon, Nikos Arechiga, and Tengyu Ma.
\newblock Learning imbalanced datasets with label-distribution-aware margin
  loss.
\newblock In \emph{Advances in Neural Information Processing Systems
  (NeurIPS)}, 2019.

\bibitem[Chawla et~al.(2002)Chawla, Bowyer, Hall, and
  Kegelmeyer]{chawla2002smote}
Nitesh~V. Chawla, Kevin~W. Bowyer, Lawrence~O. Hall, and W.~Philip Kegelmeyer.
\newblock {SMOTE}: Synthetic minority over-sampling technique.
\newblock \emph{Journal of Artificial Intelligence Research}, 16:\penalty0
  321--357, 2002.

\bibitem[Chen et~al.(2022)Chen, Ge, Tong, Wang, Song, Wang, and
  Luo]{chen2022adaptformer}
Shoufa Chen, Chongjian Ge, Zhan Tong, Jiangliu Wang, Yibing Song, Jue Wang, and
  Ping Luo.
\newblock {AdaptFormer}: Adapting vision transformers for scalable visual
  recognition.
\newblock In \emph{Advances in Neural Information Processing Systems
  (NeurIPS)}, pages 16664--16678, 2022.

\bibitem[Chu et~al.(2020)Chu, Bian, Liu, and Ling]{chu2020feature}
Peng Chu, Xiao Bian, Shaopeng Liu, and Haibin Ling.
\newblock Feature space augmentation for long-tailed data.
\newblock In \emph{European Conference on Computer Vision (ECCV)}, pages
  694--710, 2020.

\bibitem[Cui et~al.(2021)Cui, Zhong, Liu, Yu, and Jia]{cui2021paco}
Jiequan Cui, Zhisheng Zhong, Shu Liu, Bei Yu, and Jiaya Jia.
\newblock Parametric contrastive learning.
\newblock In \emph{IEEE/CVF International Conference on Computer Vision
  (ICCV)}, pages 715--724, 2021.

\bibitem[Cui et~al.(2019)Cui, Jia, Lin, Song, and Belongie]{cui2019class}
Yin Cui, Menglin Jia, Tsung-Yi Lin, Yang Song, and Serge Belongie.
\newblock Class-balanced loss based on effective number of samples.
\newblock In \emph{IEEE/CVF Conference on Computer Vision and Pattern
  Recognition (CVPR)}, pages 9268--9277, 2019.

\bibitem[Dablain et~al.(2023)Dablain, Krawczyk, and
  Chawla]{dablain2023deepsmote}
Damien Dablain, Bartosz Krawczyk, and Nitesh~V. Chawla.
\newblock {DeepSMOTE}: Fusing deep learning and {SMOTE} for imbalanced data.
\newblock \emph{IEEE Transactions on Neural Networks and Learning Systems},
  34\penalty0 (9):\penalty0 6390--6404, 2023.

\bibitem[Deng et~al.(2009)Deng, Dong, Socher, Li, Li, and
  Fei-Fei]{deng2009imagenet}
Jia Deng, Wei Dong, Richard Socher, Li-Jia Li, Kai Li, and Li Fei-Fei.
\newblock {ImageNet}: A large-scale hierarchical image database.
\newblock In \emph{IEEE Conference on Computer Vision and Pattern Recognition
  (CVPR)}, pages 248--255, 2009.

\bibitem[Dosovitskiy et~al.(2021)Dosovitskiy, Beyer, Kolesnikov, Weissenborn,
  Zhai, Unterthiner, Dehghani, Minderer, Heigold, Gelly, Uszkoreit, and
  Houlsby]{dosovitskiy2021vit}
Alexey Dosovitskiy, Lucas Beyer, Alexander Kolesnikov, Dirk Weissenborn,
  Xiaohua Zhai, Thomas Unterthiner, Mostafa Dehghani, Matthias Minderer, Georg
  Heigold, Sylvain Gelly, Jakob Uszkoreit, and Neil Houlsby.
\newblock An image is worth 16x16 words: Transformers for image recognition at
  scale.
\newblock In \emph{International Conference on Learning Representations
  (ICLR)}, 2021.

\bibitem[Feldman(2020)]{feldman2020memorization}
Vitaly Feldman.
\newblock Does learning require memorization? {A} short tale about a long tail.
\newblock In \emph{ACM SIGACT Symposium on Theory of Computing (STOC)}, pages
  954--959, 2020.

\bibitem[Feldman and Zhang(2020)]{feldman2020what}
Vitaly Feldman and Chiyuan Zhang.
\newblock What neural networks memorize and why: Discovering the long tail via
  influence estimation.
\newblock In \emph{Advances in Neural Information Processing Systems
  (NeurIPS)}, pages 2881--2891, 2020.

\bibitem[Gulrajani and Lopez-Paz(2021)]{gulrajani2021search}
Ishaan Gulrajani and David Lopez-Paz.
\newblock In search of lost domain generalization.
\newblock In \emph{International Conference on Learning Representations
  (ICLR)}, 2021.

\bibitem[Han et~al.(2024)Han, Ye, Zhou, Zhang, Hong, and Li]{han2024ldmlr}
Pengxiao Han, Changkun Ye, Jieming Zhou, Jing Zhang, Jie Hong, and Xuesong Li.
\newblock Latent-based diffusion model for long-tailed recognition.
\newblock In \emph{IEEE/CVF Conference on Computer Vision and Pattern
  Recognition Workshops (CVPRW)}, pages 2639--2648, 2024.

\bibitem[Hasegawa and Sato(2025)]{hasegawa2025multiplicative}
Naoya Hasegawa and Issei Sato.
\newblock Multiplicative logit adjustment approximates neural-collapse-aware
  decision boundary adjustment.
\newblock In \emph{International Conference on Learning Representations
  (ICLR)}, pages 97630--97662, 2025.

\bibitem[He et~al.(2016)He, Zhang, Ren, and Sun]{he2016deep}
Kaiming He, Xiangyu Zhang, Shaoqing Ren, and Jian Sun.
\newblock Deep residual learning for image recognition.
\newblock In \emph{IEEE Conference on Computer Vision and Pattern Recognition
  (CVPR)}, pages 770--778, 2016.

\bibitem[Hill et~al.(2026)Hill, LaBonte, Zhang, and
  Muthukumar]{hill2025unreasonable}
John~Collins Hill, Tyler LaBonte, Xinchen Zhang, and Vidya Muthukumar.
\newblock On the unreasonable effectiveness of last-layer retraining.
\newblock \emph{Transactions on Machine Learning Research}, 2026.

\bibitem[Holm(1979)]{holm1979simple}
Sture Holm.
\newblock A simple sequentially rejective multiple test procedure.
\newblock \emph{Scandinavian Journal of Statistics}, 6\penalty0 (2):\penalty0
  65--70, 1979.

\bibitem[Hong et~al.(2021)Hong, Han, Choi, Seo, Kim, and Chang]{hong2021lade}
Youngkyu Hong, Seungju Han, Kwanghee Choi, Seokjun Seo, Beomsu Kim, and Buru
  Chang.
\newblock Disentangling label distribution for long-tailed visual recognition.
\newblock In \emph{IEEE/CVF Conference on Computer Vision and Pattern
  Recognition (CVPR)}, pages 6626--6636, 2021.

\bibitem[Hui et~al.(2022)Hui, Belkin, and Nakkiran]{hui2022limitations}
Like Hui, Mikhail Belkin, and Preetum Nakkiran.
\newblock Limitations of neural collapse for understanding generalization in
  deep learning.
\newblock \emph{arXiv preprint arXiv:2202.08384}, 2022.

\bibitem[Izmailov et~al.(2022)Izmailov, Kirichenko, Gruver, and
  Wilson]{izmailov2022feature}
Pavel Izmailov, Polina Kirichenko, Nate Gruver, and Andrew~Gordon Wilson.
\newblock On feature learning in the presence of spurious correlations.
\newblock In \emph{Advances in Neural Information Processing Systems
  (NeurIPS)}, pages 38516--38532, 2022.

\bibitem[Jamal et~al.(2020)Jamal, Brown, Yang, Wang, and
  Gong]{jamal2020rethinking}
Muhammad~Abdullah Jamal, Matthew Brown, Ming-Hsuan Yang, Liqiang Wang, and
  Boqing Gong.
\newblock Rethinking class-balanced methods for long-tailed visual recognition
  from a domain adaptation perspective.
\newblock In \emph{IEEE/CVF Conference on Computer Vision and Pattern
  Recognition (CVPR)}, pages 7610--7619, 2020.

\bibitem[Kang et~al.(2020)Kang, Xie, Rohrbach, Yan, Gordo, Feng, and
  Kalantidis]{kang2020decoupling}
Bingyi Kang, Saining Xie, Marcus Rohrbach, Zhicheng Yan, Albert Gordo, Jiashi
  Feng, and Yannis Kalantidis.
\newblock Decoupling representation and classifier for long-tailed recognition.
\newblock In \emph{International Conference on Learning Representations
  (ICLR)}, 2020.

\bibitem[Kim and Kim(2020)]{kim2020adjusting}
Byungju Kim and Junmo Kim.
\newblock Adjusting decision boundary for class imbalanced learning.
\newblock \emph{IEEE Access}, 8:\penalty0 81674--81685, 2020.

\bibitem[Kirichenko et~al.(2023)Kirichenko, Izmailov, and
  Wilson]{kirichenko2023last}
Polina Kirichenko, Pavel Izmailov, and Andrew~Gordon Wilson.
\newblock Last layer re-training is sufficient for robustness to spurious
  correlations.
\newblock In \emph{International Conference on Learning Representations
  (ICLR)}, 2023.

\bibitem[Krizhevsky(2009)]{krizhevsky2009learning}
Alex Krizhevsky.
\newblock Learning multiple layers of features from tiny images.
\newblock Technical report, University of Toronto, 2009.

\bibitem[LaBonte et~al.(2023)LaBonte, Muthukumar, and
  Kumar]{labonte2023towards}
Tyler LaBonte, Vidya Muthukumar, and Abhishek Kumar.
\newblock Towards last-layer retraining for group robustness with fewer
  annotations.
\newblock In \emph{Advances in Neural Information Processing Systems
  (NeurIPS)}, pages 11552--11579, 2023.

\bibitem[Li et~al.(2024)Li, Hu, Lu, Lan, Cheung, and Huang]{li2024feature}
Mengke Li, Zhikai Hu, Yang Lu, Weichao Lan, Yiu-ming Cheung, and Hui Huang.
\newblock Feature fusion from head to tail for long-tailed visual recognition.
\newblock In \emph{AAAI Conference on Artificial Intelligence (AAAI)}, pages
  13581--13589, 2024.

\bibitem[Li et~al.(2021)Li, Gong, Liu, Wang, Qiao, and Cheng]{li2021metasaug}
Shuang Li, Kaixiong Gong, Chi~Harold Liu, Yulin Wang, Feng Qiao, and Xinjing
  Cheng.
\newblock {MetaSAug}: Meta semantic augmentation for long-tailed visual
  recognition.
\newblock In \emph{IEEE/CVF Conference on Computer Vision and Pattern
  Recognition (CVPR)}, pages 5212--5221, 2021.

\bibitem[Li et~al.(2018)Li, Grandvalet, and Davoine]{li2018explicit}
Xuhong Li, Yves Grandvalet, and Franck Davoine.
\newblock Explicit inductive bias for transfer learning with convolutional
  networks.
\newblock In \emph{International Conference on Machine Learning (ICML)}, pages
  2825--2834, 2018.

\bibitem[Liu and Nocedal(1989)]{liu1989limited}
Dong~C. Liu and Jorge Nocedal.
\newblock On the limited memory {BFGS} method for large scale optimization.
\newblock \emph{Mathematical Programming}, 45\penalty0 (1--3):\penalty0
  503--528, 1989.

\bibitem[Liu et~al.(2026)Liu, Chen, Tian, Cao, Liu, and Chen]{liu2026risk}
Guanliang Liu, Wenchao Chen, Long Tian, Xuefei Cao, Hongwei Liu, and Bo Chen.
\newblock Risk-bounded distribution reconstruction: Stable statistic
  calibration for long-tailed recognition.
\newblock In \emph{International Conference on Machine Learning (ICML)}, pages
  75774--75803, 2026.

\bibitem[Liu et~al.(2019)Liu, Miao, Zhan, Wang, Gong, and Yu]{liu2019large}
Ziwei Liu, Zhongqi Miao, Xiaohang Zhan, Jiayun Wang, Boqing Gong, and Stella~X.
  Yu.
\newblock Large-scale long-tailed recognition in an open world.
\newblock In \emph{IEEE/CVF Conference on Computer Vision and Pattern
  Recognition (CVPR)}, pages 2537--2546, 2019.

\bibitem[Menon et~al.(2021)Menon, Jayasumana, Rawat, Jain, Veit, and
  Kumar]{menon2021logit}
Aditya~Krishna Menon, Sadeep Jayasumana, Ankit~Singh Rawat, Himanshu Jain,
  Andreas Veit, and Sanjiv Kumar.
\newblock Long-tail learning via logit adjustment.
\newblock In \emph{International Conference on Learning Representations
  (ICLR)}, 2021.

\bibitem[Musgrave et~al.(2020)Musgrave, Belongie, and Lim]{musgrave2020metric}
Kevin Musgrave, Serge Belongie, and Ser-Nam Lim.
\newblock A metric learning reality check.
\newblock In \emph{European Conference on Computer Vision (ECCV)}, pages
  681--699, 2020.

\bibitem[Nam et~al.(2022)Nam, Kim, Lee, and Shin]{nam2022spread}
Junhyun Nam, Jaehyung Kim, Jaeho Lee, and Jinwoo Shin.
\newblock Spread spurious attribute: Improving worst-group accuracy with
  spurious attribute estimation.
\newblock In \emph{International Conference on Learning Representations
  (ICLR)}, 2022.

\bibitem[Narasimhan and Menon(2021)]{narasimhan2021training}
Harikrishna Narasimhan and Aditya~Krishna Menon.
\newblock Training over-parameterized models with non-decomposable objectives.
\newblock In \emph{Advances in Neural Information Processing Systems
  (NeurIPS)}, pages 18165--18181, 2021.

\bibitem[Oliver et~al.(2018)Oliver, Odena, Raffel, Cubuk, and
  Goodfellow]{oliver2018realistic}
Avital Oliver, Augustus Odena, Colin Raffel, Ekin~D. Cubuk, and Ian~J.
  Goodfellow.
\newblock Realistic evaluation of deep semi-supervised learning algorithms.
\newblock In \emph{Advances in Neural Information Processing Systems
  (NeurIPS)}, 2018.

\bibitem[Oquab et~al.(2024)Oquab, Darcet, Moutakanni, Vo, Szafraniec, Khalidov,
  Fernandez, Haziza, Massa, El-Nouby, Assran, Ballas, Galuba, Howes, Huang, Li,
  Misra, Rabbat, Sharma, Synnaeve, Xu, Jegou, Mairal, Labatut, Joulin, and
  Bojanowski]{oquab2024dinov2}
Maxime Oquab, Timoth{\'e}e Darcet, Th{\'e}o Moutakanni, Huy~V. Vo, Marc
  Szafraniec, Vasil Khalidov, Pierre Fernandez, Daniel Haziza, Francisco Massa,
  Alaaeldin El-Nouby, Mahmoud Assran, Nicolas Ballas, Wojciech Galuba, Russell
  Howes, Po-Yao Huang, Shang-Wen Li, Ishan Misra, Michael Rabbat, Vasu Sharma,
  Gabriel Synnaeve, Hu Xu, Herv{\'e} Jegou, Julien Mairal, Patrick Labatut,
  Armand Joulin, and Piotr Bojanowski.
\newblock {DINOv2}: Learning robust visual features without supervision.
\newblock \emph{Transactions on Machine Learning Research}, 2024.

\bibitem[Papyan et~al.(2020)Papyan, Han, and Donoho]{papyan2020prevalence}
Vardan Papyan, X.~Y. Han, and David~L. Donoho.
\newblock Prevalence of neural collapse during the terminal phase of deep
  learning training.
\newblock \emph{Proceedings of the National Academy of Sciences}, 117\penalty0
  (40):\penalty0 24652--24663, 2020.

\bibitem[Qiu et~al.(2023)Qiu, Potapczynski, Izmailov, and
  Wilson]{qiu2023simple}
Shikai Qiu, Andres Potapczynski, Pavel Izmailov, and Andrew~Gordon Wilson.
\newblock Simple and fast group robustness by automatic feature reweighting.
\newblock In \emph{International Conference on Machine Learning (ICML)}, pages
  28448--28467, 2023.

\bibitem[Radford et~al.(2021)Radford, Kim, Hallacy, Ramesh, Goh, Agarwal,
  Sastry, Askell, Mishkin, Clark, Krueger, and Sutskever]{radford2021clip}
Alec Radford, Jong~Wook Kim, Chris Hallacy, Aditya Ramesh, Gabriel Goh,
  Sandhini Agarwal, Girish Sastry, Amanda Askell, Pamela Mishkin, Jack Clark,
  Gretchen Krueger, and Ilya Sutskever.
\newblock Learning transferable visual models from natural language
  supervision.
\newblock In \emph{International Conference on Machine Learning (ICML)}, pages
  8748--8763, 2021.

\bibitem[Ramasubramanian et~al.(2024)Ramasubramanian, Rangwani, Takemori,
  Samanta, Umeda, and Babu]{ramasubramanian2024selmix}
Shrinivas Ramasubramanian, Harsh Rangwani, Sho Takemori, Kunal Samanta, Yuhei
  Umeda, and R.~Venkatesh Babu.
\newblock Selective mixup fine-tuning for optimizing non-decomposable
  objectives.
\newblock In \emph{International Conference on Learning Representations
  (ICLR)}, pages 15818--15847, 2024.

\bibitem[Rangwani et~al.(2022)Rangwani, Ramasubramanian, Takemori, Kato, Umeda,
  and Babu]{rangwani2022cost}
Harsh Rangwani, Shrinivas Ramasubramanian, Sho Takemori, Takashi Kato, Yuhei
  Umeda, and R.~Venkatesh Babu.
\newblock Cost-sensitive self-training for optimizing non-decomposable metrics.
\newblock In \emph{Advances in Neural Information Processing Systems
  (NeurIPS)}, pages 26994--27007, 2022.

\bibitem[Ren et~al.(2020)Ren, Yu, Sheng, Ma, Zhao, Yi, and Li]{ren2020balanced}
Jiawei Ren, Cunjun Yu, Shunan Sheng, Xiao Ma, Haiyu Zhao, Shuai Yi, and
  Hongsheng Li.
\newblock {Balanced Meta-Softmax} for long-tailed visual recognition.
\newblock In \emph{Advances in Neural Information Processing Systems
  (NeurIPS)}, pages 4175--4186, 2020.

\bibitem[Ren et~al.(2018)Ren, Zeng, Yang, and Urtasun]{ren2018learning}
Mengye Ren, Wenyuan Zeng, Bin Yang, and Raquel Urtasun.
\newblock Learning to reweight examples for robust deep learning.
\newblock In \emph{International Conference on Machine Learning (ICML)}, pages
  4334--4343, 2018.

\bibitem[Shao et~al.(2024)Shao, Zhu, Zhang, and Wu]{shao2024diffult}
Jie Shao, Ke Zhu, Hanxiao Zhang, and Jianxin Wu.
\newblock {DiffuLT}: Diffusion for long-tail recognition without external
  knowledge.
\newblock In \emph{Advances in Neural Information Processing Systems
  (NeurIPS)}, pages 123007--123031, 2024.

\bibitem[Shi et~al.(2024)Shi, Wei, Zhou, Shao, Han, and Li]{shi2024lift}
Jiang-Xin Shi, Tong Wei, Zhi Zhou, Jie-Jing Shao, Xin-Yan Han, and Yu-Feng Li.
\newblock Long-tail learning with foundation model: Heavy fine-tuning hurts.
\newblock In \emph{International Conference on Machine Learning (ICML)}, pages
  45014--45039, 2024.

\bibitem[Shi et~al.(2026)Shi, Wei, and Li]{shi2025lift}
Jiang-Xin Shi, Tong Wei, and Yu-Feng Li.
\newblock {LIFT+}: Lightweight fine-tuning for long-tail learning.
\newblock \emph{IEEE Transactions on Pattern Analysis and Machine
  Intelligence}, 48\penalty0 (10):\penalty0 13131--13148, 2026.

\bibitem[Shu et~al.(2019)Shu, Xie, Yi, Zhao, Zhou, Xu, and
  Meng]{shu2019metaweight}
Jun Shu, Qi Xie, Lixuan Yi, Qian Zhao, Sanping Zhou, Zongben Xu, and Deyu Meng.
\newblock {Meta-Weight-Net}: Learning an explicit mapping for sample weighting.
\newblock In \emph{Advances in Neural Information Processing Systems
  (NeurIPS)}, 2019.

\bibitem[Shwartz-Ziv et~al.(2023)Shwartz-Ziv, Goldblum, Li, Bruss, and
  Wilson]{shwartzziv2023simplifying}
Ravid Shwartz-Ziv, Micah Goldblum, Yucen Li, C.~Bayan Bruss, and Andrew~Gordon
  Wilson.
\newblock Simplifying neural network training under class imbalance.
\newblock In \emph{Advances in Neural Information Processing Systems
  (NeurIPS)}, pages 35218--35245, 2023.

\bibitem[Stromberg et~al.(2025)Stromberg, Thrampoulidis, and
  Sankar]{stromberg2025thumb}
Nathan Stromberg, Christos Thrampoulidis, and Lalitha Sankar.
\newblock Thumb on the scale: Optimal loss weighting in last layer retraining.
\newblock In \emph{Advances in Neural Information Processing Systems
  (NeurIPS)}, pages 58458--58485, 2025.

\bibitem[Sun et~al.(2025)Sun, Lu, Li, Xie, Li, Yang, Zhang, and
  Yan]{sun2025rethinking}
Siyu Sun, Han Lu, Jiangtong Li, Yichen Xie, Tianjiao Li, Xiaokang Yang, Liqing
  Zhang, and Junchi Yan.
\newblock Rethinking classifier re-training in long-tailed recognition: Label
  over-smooth can balance.
\newblock In \emph{International Conference on Learning Representations
  (ICLR)}, pages 26681--26697, 2025.

\bibitem[Tang et~al.(2020)Tang, Huang, and Zhang]{tang2020long}
Kaihua Tang, Jianqiang Huang, and Hanwang Zhang.
\newblock Long-tailed classification by keeping the good and removing the bad
  momentum causal effect.
\newblock In \emph{Advances in Neural Information Processing Systems
  (NeurIPS)}, pages 1513--1524, 2020.

\bibitem[Terven et~al.(2026)Terven, C{\'o}rdova-Esparza, Romero-Gonzalez,
  Ch{\'a}vez-Urbiola, Willars-Rodr{\'i}guez, Hurtado~Ramos, Ramirez~Pedraza,
  and Alfonso~Francia]{terven2026strong}
Juan~R. Terven, Diana~M. C{\'o}rdova-Esparza, Julio~Alejandro Romero-Gonzalez,
  Edgar~Arturo Ch{\'a}vez-Urbiola, Francisco~Javier Willars-Rodr{\'i}guez,
  Juan~Bautista Hurtado~Ramos, Alfonso Ramirez~Pedraza, and Gendry
  Alfonso~Francia.
\newblock A strong {Balanced-Softmax} classifier-retraining baseline for
  long-tailed recognition.
\newblock \emph{arXiv preprint arXiv:2607.09832}, 2026.

\bibitem[Van~Horn et~al.(2018)Van~Horn, Mac~Aodha, Song, Cui, Sun, Shepard,
  Adam, Perona, and Belongie]{vanhorn2018inaturalist}
Grant Van~Horn, Oisin Mac~Aodha, Yang Song, Yin Cui, Chen Sun, Alex Shepard,
  Hartwig Adam, Pietro Perona, and Serge Belongie.
\newblock The {iNaturalist} species classification and detection dataset.
\newblock In \emph{IEEE/CVF Conference on Computer Vision and Pattern
  Recognition (CVPR)}, pages 8769--8778, 2018.

\bibitem[Vigneswaran et~al.(2021)Vigneswaran, Law, Balasubramanian, and
  Tapaswi]{vigneswaran2021tailcalib}
Rahul Vigneswaran, Marc~T. Law, Vineeth~N. Balasubramanian, and Makarand
  Tapaswi.
\newblock Feature generation for long-tail classification.
\newblock In \emph{Indian Conference on Computer Vision, Graphics and Image
  Processing (ICVGIP)}, pages 1--9, 2021.

\bibitem[Wang et~al.(2021{\natexlab{a}})Wang, Lukasiewicz, Hu, Cai, and
  Xu]{wang2021rsg}
Jianfeng Wang, Thomas Lukasiewicz, Xiaolin Hu, Jianfei Cai, and Zhenghua Xu.
\newblock {RSG}: A simple but effective module for learning imbalanced
  datasets.
\newblock In \emph{IEEE/CVF Conference on Computer Vision and Pattern
  Recognition (CVPR)}, pages 3784--3793, 2021{\natexlab{a}}.

\bibitem[Wang et~al.(2021{\natexlab{b}})Wang, Lian, Miao, Liu, and
  Yu]{wang2021ride}
Xudong Wang, Long Lian, Zhongqi Miao, Ziwei Liu, and Stella~X. Yu.
\newblock Long-tailed recognition by routing diverse distribution-aware
  experts.
\newblock In \emph{International Conference on Learning Representations
  (ICLR)}, 2021{\natexlab{b}}.

\bibitem[Wang et~al.(2019)Wang, Pan, Song, Zhang, Wu, and Huang]{wang2019isda}
Yulin Wang, Xuran Pan, Shiji Song, Hong Zhang, Cheng Wu, and Gao Huang.
\newblock Implicit semantic data augmentation for deep networks.
\newblock In \emph{Advances in Neural Information Processing Systems
  (NeurIPS)}, 2019.

\bibitem[Wei et~al.(2023)Wei, Narasimhan, Amid, Chu, Liu, and
  Kumar]{wei2023distributionally}
Jiaheng Wei, Harikrishna Narasimhan, Ehsan Amid, Wen-Sheng Chu, Yang Liu, and
  Abhishek Kumar.
\newblock Distributionally robust post-hoc classifiers under prior shifts.
\newblock In \emph{International Conference on Learning Representations
  (ICLR)}, 2023.

\bibitem[Wu et~al.(2019)Wu, Chen, Wang, Ye, Liu, Guo, and Fu]{wu2019large}
Yue Wu, Yinpeng Chen, Lijuan Wang, Yuancheng Ye, Zicheng Liu, Yandong Guo, and
  Yun Fu.
\newblock Large scale incremental learning.
\newblock In \emph{IEEE/CVF Conference on Computer Vision and Pattern
  Recognition (CVPR)}, pages 374--382, 2019.

\bibitem[Xie et~al.(2017)Xie, Girshick, Doll{\'a}r, Tu, and
  He]{xie2017aggregated}
Saining Xie, Ross Girshick, Piotr Doll{\'a}r, Zhuowen Tu, and Kaiming He.
\newblock Aggregated residual transformations for deep neural networks.
\newblock In \emph{IEEE Conference on Computer Vision and Pattern Recognition
  (CVPR)}, pages 1492--1500, 2017.

\bibitem[Zang et~al.(2021)Zang, Huang, and Loy]{zang2021fasa}
Yuhang Zang, Chen Huang, and Chen~Change Loy.
\newblock {FASA}: Feature augmentation and sampling adaptation for long-tailed
  instance segmentation.
\newblock In \emph{IEEE/CVF International Conference on Computer Vision
  (ICCV)}, pages 3457--3466, 2021.

\bibitem[Zhang et~al.(2021)Zhang, Li, Yan, He, and Sun]{zhang2021disalign}
Songyang Zhang, Zeming Li, Shipeng Yan, Xuming He, and Jian Sun.
\newblock Distribution alignment: A unified framework for long-tail visual
  recognition.
\newblock In \emph{IEEE/CVF Conference on Computer Vision and Pattern
  Recognition (CVPR)}, pages 2361--2370, 2021.

\bibitem[Zhang et~al.(2026)Zhang, Li, and Zhu]{zhang2026why}
Shuo Zhang, Chenqi Li, and Tingting Zhu.
\newblock Why not hyperparameter-friendly optimisation? {A} monotonic adaptive
  norm rescaling approach for long-tailed recognition.
\newblock In \emph{IEEE/CVF Conference on Computer Vision and Pattern
  Recognition (CVPR)}, pages 36947--36956, 2026.

\bibitem[Zhang et~al.(2022)Zhang, Hooi, Hong, and Feng]{zhang2022sade}
Yifan Zhang, Bryan Hooi, Lanqing Hong, and Jiashi Feng.
\newblock Self-supervised aggregation of diverse experts for test-agnostic
  long-tailed recognition.
\newblock In \emph{Advances in Neural Information Processing Systems
  (NeurIPS)}, pages 34077--34090, 2022.

\bibitem[Zhang et~al.(2023)Zhang, Kang, Hooi, Yan, and Feng]{zhang2023deep}
Yifan Zhang, Bingyi Kang, Bryan Hooi, Shuicheng Yan, and Jiashi Feng.
\newblock Deep long-tailed learning: A survey.
\newblock \emph{IEEE Transactions on Pattern Analysis and Machine
  Intelligence}, 45\penalty0 (9):\penalty0 10795--10816, 2023.

\bibitem[Zhong et~al.(2021)Zhong, Cui, Liu, and Jia]{zhong2021mislas}
Zhisheng Zhong, Jiequan Cui, Shu Liu, and Jiaya Jia.
\newblock Improving calibration for long-tailed recognition.
\newblock In \emph{IEEE/CVF Conference on Computer Vision and Pattern
  Recognition (CVPR)}, pages 16489--16498, 2021.

\bibitem[Zhou et~al.(2014)Zhou, Lapedriza, Xiao, Torralba, and
  Oliva]{zhou2014places}
Bolei Zhou, Agata Lapedriza, Jianxiong Xiao, Antonio Torralba, and Aude Oliva.
\newblock Learning deep features for scene recognition using {Places} database.
\newblock In \emph{Advances in Neural Information Processing Systems
  (NeurIPS)}, pages 487--495, 2014.

\bibitem[Zhou et~al.(2020)Zhou, Cui, Wei, and Chen]{zhou2020bbn}
Boyan Zhou, Quan Cui, Xiu-Shen Wei, and Zhao-Min Chen.
\newblock {BBN}: Bilateral-branch network with cumulative learning for
  long-tailed visual recognition.
\newblock In \emph{IEEE/CVF Conference on Computer Vision and Pattern
  Recognition (CVPR)}, pages 9719--9728, 2020.

\bibitem[Zhu et~al.(2022)Zhu, Wang, Chen, Chen, and Jiang]{zhu2022bcl}
Jianggang Zhu, Zheng Wang, Jingjing Chen, Yi-Ping~Phoebe Chen, and Yu-Gang
  Jiang.
\newblock Balanced contrastive learning for long-tailed visual recognition.
\newblock In \emph{IEEE/CVF Conference on Computer Vision and Pattern
  Recognition (CVPR)}, pages 6908--6917, 2022.

\end{thebibliography}
}

\clearpage
\setcounter{section}{0}\setcounter{table}{0}\setcounter{figure}{0}\setcounter{equation}{0}
\renewcommand{\thesection}{S\arabic{section}}\renewcommand{\theHsection}{S\arabic{section}}
\renewcommand{\thetable}{S\arabic{table}}\renewcommand{\theHtable}{S\arabic{table}}
\renewcommand{\thefigure}{S\arabic{figure}}\renewcommand{\theHfigure}{S\arabic{figure}}
\renewcommand{\theequation}{S\arabic{equation}}\renewcommand{\theHequation}{S\arabic{equation}}
\twocolumn[{\renewcommand\twocolumn[1][]{\begingroup#1\par\endgroup}\maketitlesupplementary}]
\section{Protocol and Reproducibility}
\label{app:spec}
\subsection{Audit of published protocols}
\label{app:auditlit}
The released MiSLAS~\cite{zhong2021mislas} code retains the epoch with the top test accuracy, and the repository does not include the balanced validation list.
Hence, if the released checkpoints were selected on test, the MiSLAS rows in \cref{tab:released} would favor MiSLAS.
In turn, the refit and cRT $+$ split, which begin from the same checkpoints, would inherit that selection.
Finally, although the repository of LIFT~\cite{shi2024lift} contains validation lists for ImageNet-LT and Places-LT, the released code loads only training and test image lists, so the validation lists are unused.

\subsection{Datasets and first-stage ERM recipes}
\label{app:recipes}\label{app:audit}\label{app:reproduction}
\begin{table*}[htbp]\centering\footnotesize\setlength{\tabcolsep}{3.5pt}
\caption{\textbf{First-stage recipes and reproduced ERM baselines.}
The column \emph{ERM, ours} reports the five-seed mean balanced test accuracy of our ERM checkpoints, on CIFAR-LT for $\rho=100$, $50$, and $10$.
Converted from top-1 error, the CIFAR-LT reference values are cross-entropy measurements from the same ResNet-32 recipe.
\citet{cao2019learning} supply $\rho=100$ and $\rho=10$, and \citet{cui2019class} supply $\rho=50$, which \citet{cao2019learning} do not report.
The Places-LT reference is the jointly trained model reported by \citet{kang2020decoupling}.
The ImageNet-LT reference is the range of three 90-epoch ResNeXt-50 reproductions, $43.1$~\cite{hong2021lade}, $45.0$~\cite{tang2020long} and $45.5$~\cite{zhang2023deep}.}
\label{tab:recipes}
\resizebox{\ifdim\width>\linewidth\linewidth\else\width\fi}{!}{\begin{tabular}{@{}p{2.0cm}p{6.6cm}p{3.4cm}p{2.5cm}p{1.9cm}@{}}
\toprule
Benchmark & First stage (SGD, momentum $0.9$) & Augmentation & ERM, ours & Reference \\
\midrule
\raggedright \mbox{CIFAR-10-LT} \cite{krizhevsky2009learning} & \raggedright ResNet-32~\cite{he2016deep} from scratch; 200 epochs, batch 128, weight decay $2{\times}10^{-4}$; rate $0.1$, five-epoch warm-up, times $0.01$ at epoch 160 and $10^{-4}$ at epoch 180 & \raggedright $32{\times}32$ crops of the 4-pixel-padded image, flip & 70.1, 76.7, 86.4 & 70.4, 74.8, 86.4 \tabularnewline
\raggedright CIFAR-100-LT & \raggedright as CIFAR-10-LT & \raggedright as CIFAR-10-LT & 39.3, 44.4, 56.8 & 38.3, 43.9, 55.7 \tabularnewline
\raggedright Places-LT & \raggedright ImageNet-pretrained~\cite{deng2009imagenet} ResNet-152 (torchvision), last block and classifier; 30 epochs, batch 128, weight decay $5{\times}10^{-4}$; rate $0.01$, two-epoch warm-up, times $0.1$ at epoch 20 and $0.01$ at epoch 25 & \raggedright random resized crop, scale $(0.5,1)$, flip & 29.0 & 30.2 \tabularnewline
\raggedright ImageNet-LT & \raggedright ResNeXt-50~\cite{xie2017aggregated} from scratch; 90 epochs, batch 512, weight decay $5{\times}10^{-4}$; rate $0.2$, five-epoch warm-up, cosine & \raggedright random resized crop, flip, color jitter $0.4$ & 47.1 & 43.1--45.5 \tabularnewline
\bottomrule
\end{tabular}
}
\end{table*}
On CIFAR-LT, for class $i\in\{0,\dots,C-1\}$, the number retained is $n_{\max}\rho^{-i/(C-1)}$ of the $n_{\max}$ images belonging to it, rounded to the nearest whole number.
The long-tailed subset is resampled for every seed.
After the long-tailed subset has taken its images, the training images that remain are the source of the balanced split.
Because only the largest class retains its full original pool of images, its split images are drawn from its own long-tailed subset and are removed from the training set.
Therefore, the realized imbalance ratios are slightly below the nominal ones, for instance $98.0$ on CIFAR-100-LT at $\rho=100$.
On Places-LT, in contrast to our recipe, \citet{kang2020decoupling} begin with a Caffe ResNet-152, fine-tune the backbone while we update only the final block, apply color jitter, and retain the default crop scale.
These differences may account in part for the weaker performance of our Places-LT baseline (\cref{tab:recipes}).

\subsection{Split weighting and sampling frequency}
\label{app:weighting}
Under the \emph{matched} weight, every split image is assigned the same weight as a real training image.
This weight is applied to every result whose pool includes the split.
However, the fraction of all draws held by the split varies among the refit, the samplers, and the generators (\cref{tab:exposure}), and so does the number of draws each split image receives over a run.
On both Places-LT and ImageNet-LT, LWS, DisAlign calibration and MiSLAS LAS extract fresh augmented features each epoch, whereas the other methods and the generators reuse a bank of four augmented views for each training image, each view weighted by $1/4$.

\subsection{The refit and the shared routine}
\label{app:bounds}
All retraining methods and generators share one routine: ten epochs, a batch size of 512, SGD with momentum $0.9$, a weight decay of $2{\times}10^{-4}$, and a cosine-shaped learning-rate schedule.
The per-epoch step count is $\lceil n_{\text{LT}}/512\rceil$ for $n_{\text{LT}}$ long-tailed images, no matter how many samples each method contributes.

The refit consists of a linear layer on the frozen penultimate features, with the objective of \cref{eq:refit}.
Starting from the checkpoint's classifier $(W_0,b_0)$, each training run uses SGD for 30 epochs, with a batch size of 512, a momentum of $0.9$, and a cosine schedule.
Thus, the reported head is the SGD iterate after these $T=30\lceil n/512\rceil$ steps from $(W_0,b_0)$, not the minimizer of \cref{eq:refit}.
The learning rate is selected from $\{0.1,0.01,0.001\}$, the default grid.
On our CIFAR checkpoints, it is selected from $\{1,0.3,0.1,0.01,0.001\}$, and on the CLIP~\cite{radford2021clip} regimes from $\{0.1,0.01,0.001,10^{-4}\}$.
For the two-fold selection, alternating indices divide the split images of each class into two halves, and for every rate, with the same seed, a head is fitted on each half, starting from the checkpoint's classifier, and evaluated on the other half.
The rate with the largest summed balanced accuracy is retained, with ties favoring the larger rate, and the head is then refitted on the complete split at that rate, starting from the checkpoint's classifier.
Test labels are used only for the final score.
On the released checkpoints and the CLIP~\cite{radford2021clip} regimes, $(W_0,b_0)$ is the released or trained classifier, which is also the classifier that \cref{tab:released} and \cref{tab:clip} score.
After the per-class scales learned by MiSLAS and LWS are folded into the rows and bias of $(W_0,b_0)$, all weights are fitted.
In contrast, LWS itself fits only the scale values.
Cosine classifiers (SADE~\cite{zhang2022sade}, BCL~\cite{zhu2022bcl}, the BS-cRT~\cite{terven2026strong} checkpoints of~\cref{app:bscrt} and CLIP) are fitted in their own space.
Specifically, the head is initialized from row-normalized released weights, and the scale multiplies the $\ell_2$-normalized features.
Hence, every fitted head begins at the released accuracy.
Within this space, an unconstrained affine head is fitted by~\cref{eq:refit}, with its rows not renormalized and a zero-initialized bias.
On SADE, the head acts on the concatenated features of the three experts, which can therefore be reweighted per class.

\subsection{Methods and their hyperparameter selection}
\label{app:methods}\label{app:hparams}\label{app:lr}\label{app:los}
\begin{table*}[htbp]\centering\footnotesize\setlength{\tabcolsep}{3.5pt}
\caption{\textbf{Our implementations of the compared methods and their selection.}
The retraining methods and generators rely on the shared routine (\cref{app:bounds}), take their rates from the refit's grid, and choose them on the split when the methods are not fitted on it, or by two-fold selection inside the split when they are.
At scale, $0.3$ is also part of TailCalib's grid on Places-LT, while the grids of SAMN and LOS both reach down to $10^{-5}$ and $0$.
Braces indicate the values searched on the split.
In the selected rates, a semicolon separates the selections without and with split fitting, and a slash separates different selections across seeds.
On CIFAR-LT, the three entries are for $\rho=100$, $50$, and $10$.
$^\S$The values for CIFAR-100-LT are TailCalib's published ones.
Elsewhere, they are selected on the split.}
\label{tab:hparams}
\begin{tabular}{@{}p{0.13\linewidth} p{0.53\linewidth} p{0.30\linewidth}@{}}
\toprule
Method & As implemented & Hyperparameter search and selected settings \\
\midrule
\raggedright Refit & \raggedright linear head on the frozen features, \cref{eq:refit}, warm-started from the checkpoint's classifier, 30 epochs & \raggedright rate \{0.1, 0.01, 0.001\}, on CIFAR \{1, 0.3, 0.1, 0.01, 0.001\}, two-fold within the split in each of its three runs; selected at scale: $0.01$ in every run \tabularnewline
\raggedright cRT~\cite{kang2020decoupling} & \raggedright class-balanced retraining of the classifier, warm-started from the first-stage classifier & \raggedright rates: Places-LT 0.01; 0.01, ImageNet-LT 0.01; 0.01 \tabularnewline
\raggedright cRT with BS loss & \raggedright cRT with the Balanced Softmax loss~\cite{ren2020balanced} in place of balanced sampling; logit offset: the log class prior of the pool it samples, split included & \raggedright rates: Places-LT 0.01; 0.1/0.01, ImageNet-LT 0.01; 0.1/0.01 \tabularnewline
\raggedright LWS~\cite{kang2020decoupling} & \raggedright per-class scales of the logits, bias included, as in Kang \etal's code & \raggedright rates: Places-LT 0.1; 0.1, ImageNet-LT 0.1/0.01; 0.1/0.01 \tabularnewline
\raggedright DisAlign~\cite{zhang2021disalign} calibration & \raggedright DisAlign's adaptive calibration function, initialized at the identity, with cross-entropy and balanced sampling in place of its generalized re-weighting loss & \raggedright rates: Places-LT 0.1; 0.1, ImageNet-LT 0.1; 0.1/0.01 \tabularnewline
\raggedright WB~\cite{alshammari2022weight} MaxNorm & \raggedright every class row capped after each step at the median row norm of the checkpoint's classifier (not searched); cross-entropy, balanced sampling & \raggedright rate, at scale also $10^{-4}$ without the split; rates: Places-LT 0.001/$10^{-4}$; 0.01, ImageNet-LT 0.01/0.001; 0.01 \tabularnewline
\raggedright MiSLAS~\cite{zhong2021mislas} LAS & \raggedright label-aware smoothing with $\epsilon\in[0,0.3]$, MiSLAS's ImageNet-LT range, on every benchmark; without MiSLAS's batch-normalization shift and its jointly trained LWS module; with the split, $\epsilon$ follows the pool's class counts & \raggedright rates: Places-LT 0.01; 0.01, ImageNet-LT 0.01; 0.01 \tabularnewline
\raggedright SAMN~\cite{zhang2026why} & \raggedright scales and offsets non-increasing in the class count through an isotonic projection, as in the authors' code; instance-balanced, as its CE variant; at scale only & \raggedright rate \{0.1, 0.01, 0.001, $10^{-4}$, $10^{-5}$, 0\}; rates: Places-LT $10^{-5}$; $10^{-5}$, ImageNet-LT $10^{-4}$; 0.001/$10^{-4}$ \tabularnewline
\raggedright LOS~\cite{sun2025rethinking} & \raggedright cross-entropy on targets with $1-\epsilon$ on the label and $\epsilon/C$ on every class, instance-balanced; last of ten epochs, backbone in evaluation mode; at scale only & \raggedright smoothing \{0.8, 0.9, 0.95, 0.98, 0.99, 0.995\} with SAMN's rates; rates: Places-LT 0.001; 0.001, ImageNet-LT 0.001; 0.001 \tabularnewline
\raggedright FeatGauss & \raggedright FASA's per-class diagonal Gaussian~\cite{zang2021fasa} without its validation-driven sampling adaptation, with its statistics from one unaugmented pass and its samples clipped at zero & \raggedright noise scale \{0.5, 1\} with the rate; 0.5 at the shared rate; rates: Places-LT 0.01; 0.01, ImageNet-LT 0.01; 0.01 \tabularnewline
\raggedright TailCalib~\cite{vigneswaran2021tailcalib} & \raggedright samples generated as in the authors' code, from $\ell_2$-normalized features raised to the power $\lambda$, with the $M$ classes whose means are nearest to the instance, its own class among the candidates, and $\alpha$ added to every covariance entry; class statistics from one unaugmented pass; each sample mapped back by the power $1/\lambda$ and rescaled to its source instance's norm; runs the shared routine on raw features & \raggedright $(\lambda,M,\alpha)$ over \{0.9, 1.0\}, \{2, 3\}, \{0, 0.1, 0.2\}, once per setting on the whole split, pooled over seeds, kept with the split: CIFAR-100-LT$^\S$ $(1.0, 3, 0)$, $(0.9, 2, 0.2)$, $(0.9, 2, 0)$; CIFAR-10-LT $(1.0, 3, 0.2)$, $(0.9, 2, 0.2)$, $(0.9, 3, 0.1)$; Places-LT $(0.9, 3, 0.1)$; ImageNet-LT $(1.0, 2, 0.1)$; rates: Places-LT 0.1; 0.1/0.01, ImageNet-LT 0.01; 0.1/0.01 \tabularnewline
\raggedright LA~\cite{menon2021logit} (post-hoc) & \raggedright subtracts $\tau\log\pi_c$, with $\pi_c$ the class prior of the training set & \raggedright $\tau\in\{0,0.25,\dots,2.5,3\}$, one per setting on the split accuracy averaged over seeds: CIFAR-10-LT 2, 1.5, 1.25; CIFAR-100-LT 1.5, 1.75, 1.5; Places-LT 1.25; ImageNet-LT 1 \tabularnewline
\raggedright $\tau$-norm~\cite{kang2020decoupling} & \raggedright rescales each classifier row by its norm to the power $-\tau$ and drops the bias, as Kang \etal's code does & \raggedright $\tau\in\{0.25,\dots,1.5,2\}$, selected as LA's $\tau$: CIFAR-10-LT 2, 2, 1.25; CIFAR-100-LT 0.75, 1, 1.25; Places-LT 1; ImageNet-LT 0.75 \tabularnewline
\raggedright Prior2Posterior~\cite{bhat2025prior2posterior} & \raggedright subtracts $\alpha\log P^m(y)$, with $P^m$ the mean softmax output over the long-tailed training images & \raggedright $\alpha$ on LA's grid, selected as LA's $\tau$: Places-LT $1$, ImageNet-LT $1$ \tabularnewline
\raggedright Multiplicative LA~\cite{hasegawa2025multiplicative} & \raggedright multiplies the logit of class $c$, bias included, by $n_c^{-\gamma}$, as in the authors' code; our classifiers keep their learned row norms & \raggedright $\gamma\in\{0,0.05,\dots,2\}$, selected as LA's $\tau$: Places-LT $0.15$, ImageNet-LT $0.1$ \tabularnewline
\bottomrule
\end{tabular}
\end{table*}
On CIFAR, each stochastic method receives three training runs per seed.
At scale, the refit and the methods given the split receive three retraining runs per seed, whereas the remaining methods receive one.
Any control that uses fewer seeds or fewer runs reports its count.

The test split is not used to select any hyperparameter listed in~\cref{tab:hparams}.
Apart from the oracle comparator of \cref{sec:protocol}, we use test results only for descriptive choices that name or order results: the strongest other method without and with the split at the shared rate (\cref{tab:largefull}, and the rows of \cref{tab:holm} marked rate $0.1$), the strongest CIFAR arm given the split in \cref{tab:holm,tab:boot}, the strongest method without the split and the strongest arm given the split on Kang \etal's checkpoints (\cref{tab:decoupling}), and the strongest of the three compared heads on CLIP (\cref{tab:clip}).
On Places-LT, SAMN remains near its frequency-based initialization because its selected rate is $10^{-5}$.
This initialization alone reaches $36.4$ at rate $0$, close to tuned LA (\cref{tab:largevalues}).
On both benchmarks and with or without the split in the retraining pool, LOS selects the smallest smoothing in its extended grid, $0.8$.
This smoothing is well below the value used by the authors of LOS.
Prior2Posterior obtains the model prior $P^m$ by averaging the softmax outputs of the long-tailed training images, as \citet{bhat2025prior2posterior} do in their Eq.~27 for a cross-entropy model.
Therefore, the split only selects $\alpha$.
Finally, at scale, the selected learning rates at the upper edge of the grid belong mostly to LWS and DisAlign calibration, and the grid bounds them.

\subsection{Additional control tests}
\label{app:controls}
\paragraph{Per-class offsets fitted on the split.}\label{app:offsets}
The tuned LA variant fitted on the split keeps the classifier weights from the checkpoint untouched and fits one logit offset for each class.
This variant starts from the checkpoint's bias and uses the refit's 30 epochs together with a two-fold rate selection over $\{1000,300,100,10,1,0.1\}$.
Unlike the refit, the offsets are fitted without weight decay, which would pull them toward zero instead of toward the tuned LA offsets.

\paragraph{The refit stops far from the minimizer of its objective.}
\label{app:convex}
At scale, we solve \cref{eq:refit} to its minimizer on the checkpoint features with full-batch L-BFGS~\cite{liu1989limited} until the gradient norm drops below $10^{-6}$ (See \cref{tab:convexmain}).
We also solve the L2-SP objective~\cite{li2018explicit} anchored to the checkpoint classifier for each strength $\lambda\in\{20,\allowbreak 6,\allowbreak 2,\allowbreak 0.6,\allowbreak 0.2,\allowbreak 0.06,\allowbreak 0.02,\allowbreak 0.006,\allowbreak 0.002,\allowbreak 6{\times}10^{-4},\allowbreak 2{\times}10^{-4}\}$.
This objective replaces the weight decay from \cref{eq:refit} with the penalty $\frac{\lambda}{2}(\lVert W-W_0\rVert_F^2+\lVert b-b_0\rVert_2^2)$.
Its strength is selected two-fold within the fitting set, across the two halves from the refit's rate selection.
Each objective is solved on the full split.
To isolate the pull toward the checkpoint classifier from the strength of the penalty, we additionally solve \cref{eq:refit} with the weight-decay strength selected by the same procedure.
This plain L2 fit uses the same grid, features, folds, solver and tolerance as L2-SP.

\paragraph{The randomly initialized refit.}
\label{app:coldstart}
The randomly initialized refit of \cref{sec:decides} trains for at least 1,200 SGD steps and selects its rate two-fold inside the split from $\{1, 0.1, 0.01, 0.001, 10^{-4}\}$.

\begin{table*}[htbp]
\centering\footnotesize\setlength{\tabcolsep}{3.5pt}
\caption{\textbf{Balanced accuracy on CIFAR-LT.}
The value is the mean $\pm$ std over five seeds, with three runs per seed for each retraining method and the refit.
Bold: best per block at the displayed precision, ties all bold.
The $\tau=1$ row and the refit row are excluded from ranking.
$^\sharp$Selected on the split: $\tau$ in every setting and TailCalib's values in all settings except CIFAR-100-LT.
Methods marked with $^\circ$ are adapted to the shared retraining routine (\cref{sec:protocol} and \cref{app:methods}).
$^\dagger$Rate selected over $\{1,0.3,0.1,0.01,0.001\}$, and FeatGauss's noise scale over $\{0.5,1\}$, on the split in every row with the dagger, including the first block.
In the equal-supervision block, this selection is two-fold within the split.}
\label{tab:main}
\resizebox{\ifdim\width>\linewidth\linewidth\else\width\fi}{!}{\begin{tabular}{lcccccc}
\toprule
 & \multicolumn{3}{c}{CIFAR-10-LT} & \multicolumn{3}{c}{CIFAR-100-LT} \\
\cmidrule(lr){2-4}\cmidrule(lr){5-7}
Method & $\rho$=100 & $\rho$=50 & $\rho$=10 & $\rho$=100 & $\rho$=50 & $\rho$=10 \\
\midrule
\multicolumn{7}{l}{\emph{Post-hoc on the same ERM checkpoint; one budget for every retraining method}} \\
LA (post-hoc), $\tau=1$ & 76.7{\scriptsize$\pm$0.3} & 81.4{\scriptsize$\pm$0.4} & 87.7{\scriptsize$\pm$0.3} & 43.3{\scriptsize$\pm$1.2} & 47.7{\scriptsize$\pm$0.5} & 58.5{\scriptsize$\pm$0.6} \\
LA (post-hoc), tuned $\tau$$^{\sharp}$ & \textbf{79.5}{\scriptsize$\pm$0.3} & \textbf{82.7}{\scriptsize$\pm$0.3} & \textbf{87.9}{\scriptsize$\pm$0.2} & 43.5{\scriptsize$\pm$1.1} & 47.7{\scriptsize$\pm$0.6} & \textbf{58.6}{\scriptsize$\pm$0.4} \\
$\tau$-norm, tuned $\tau$$^{\sharp}$ & 78.1{\scriptsize$\pm$0.3} & 82.1{\scriptsize$\pm$0.5} & 87.5{\scriptsize$\pm$0.2} & 43.1{\scriptsize$\pm$1.1} & 47.6{\scriptsize$\pm$0.3} & 57.6{\scriptsize$\pm$0.4} \\
LWS$^{\dagger}$ & 73.9{\scriptsize$\pm$0.6} & 79.4{\scriptsize$\pm$0.5} & 87.3{\scriptsize$\pm$0.3} & 42.3{\scriptsize$\pm$0.9} & 46.8{\scriptsize$\pm$0.6} & 58.1{\scriptsize$\pm$0.4} \\
cRT (warm start)$^{\dagger}$ & 74.6{\scriptsize$\pm$0.5} & 80.2{\scriptsize$\pm$0.5} & 87.5{\scriptsize$\pm$0.3} & 42.8{\scriptsize$\pm$1.1} & 47.2{\scriptsize$\pm$0.6} & 58.2{\scriptsize$\pm$0.5} \\
cRT with BS loss (warm start)$^{\dagger}$ & 76.4{\scriptsize$\pm$0.5} & 81.3{\scriptsize$\pm$0.3} & 87.8{\scriptsize$\pm$0.3} & \textbf{43.7}{\scriptsize$\pm$1.1} & 47.8{\scriptsize$\pm$0.7} & 58.3{\scriptsize$\pm$0.4} \\
DisAlign calibration, CE loss$^{\dagger}$ & 74.1{\scriptsize$\pm$0.6} & 79.6{\scriptsize$\pm$0.5} & 87.2{\scriptsize$\pm$0.5} & 42.4{\scriptsize$\pm$1.0} & 46.8{\scriptsize$\pm$0.6} & 58.0{\scriptsize$\pm$0.4} \\
WB MaxNorm$^{\circ\dagger}$ & 74.7{\scriptsize$\pm$0.4} & 80.2{\scriptsize$\pm$0.6} & 87.4{\scriptsize$\pm$0.4} & 42.8{\scriptsize$\pm$1.2} & 47.1{\scriptsize$\pm$0.7} & 58.3{\scriptsize$\pm$0.5} \\
MiSLAS LAS$^{\circ\dagger}$ & 79.0{\scriptsize$\pm$0.3} & 81.9{\scriptsize$\pm$0.2} & 87.5{\scriptsize$\pm$0.4} & 43.3{\scriptsize$\pm$1.2} & \textbf{48.0}{\scriptsize$\pm$0.6} & 58.0{\scriptsize$\pm$0.4} \\
FeatGauss$^{\dagger}$ & 74.3{\scriptsize$\pm$0.6} & 79.6{\scriptsize$\pm$0.8} & 87.2{\scriptsize$\pm$0.5} & 43.0{\scriptsize$\pm$1.1} & 47.6{\scriptsize$\pm$0.6} & 58.3{\scriptsize$\pm$0.5} \\
TailCalib$^{\circ\sharp\dagger}$ & 78.9{\scriptsize$\pm$0.4} & 82.5{\scriptsize$\pm$0.3} & \textbf{87.9}{\scriptsize$\pm$0.3} & 43.3{\scriptsize$\pm$1.1} & 47.9{\scriptsize$\pm$0.6} & 58.4{\scriptsize$\pm$0.5} \\
\midrule
\multicolumn{7}{l}{\emph{Equal supervision: the same methods given the balanced split at a real image's weight}} \\
cRT $+$ split$^{\dagger}$ & 78.8{\scriptsize$\pm$0.4} & 82.0{\scriptsize$\pm$0.6} & 87.7{\scriptsize$\pm$0.3} & 44.3{\scriptsize$\pm$0.9} & 48.4{\scriptsize$\pm$0.4} & 58.5{\scriptsize$\pm$0.3} \\
cRT with BS loss $+$ split$^{\dagger}$ & 79.1{\scriptsize$\pm$0.3} & 82.4{\scriptsize$\pm$0.5} & 87.8{\scriptsize$\pm$0.2} & 44.6{\scriptsize$\pm$1.0} & 48.5{\scriptsize$\pm$0.5} & \textbf{58.6}{\scriptsize$\pm$0.3} \\
LWS $+$ split$^{\dagger}$ & 77.4{\scriptsize$\pm$0.4} & 81.4{\scriptsize$\pm$0.5} & 87.3{\scriptsize$\pm$0.3} & 43.6{\scriptsize$\pm$1.1} & 48.1{\scriptsize$\pm$0.5} & 58.3{\scriptsize$\pm$0.4} \\
DisAlign calibration $+$ split$^{\dagger}$ & 77.7{\scriptsize$\pm$0.4} & 81.5{\scriptsize$\pm$0.4} & 87.4{\scriptsize$\pm$0.2} & 43.3{\scriptsize$\pm$1.4} & 47.7{\scriptsize$\pm$0.8} & 58.1{\scriptsize$\pm$0.4} \\
WB MaxNorm $+$ split$^{\circ\dagger}$ & 78.8{\scriptsize$\pm$0.4} & 82.0{\scriptsize$\pm$0.5} & 87.7{\scriptsize$\pm$0.2} & 44.4{\scriptsize$\pm$1.0} & 48.4{\scriptsize$\pm$0.5} & 58.4{\scriptsize$\pm$0.2} \\
MiSLAS LAS $+$ split$^{\circ\dagger}$ & 79.1{\scriptsize$\pm$0.4} & 82.4{\scriptsize$\pm$0.3} & 87.6{\scriptsize$\pm$0.3} & 43.4{\scriptsize$\pm$1.1} & 47.4{\scriptsize$\pm$0.4} & 57.9{\scriptsize$\pm$0.4} \\
FeatGauss $+$ split$^{\dagger}$ & 78.5{\scriptsize$\pm$0.4} & 81.7{\scriptsize$\pm$0.6} & 87.3{\scriptsize$\pm$0.5} & 44.6{\scriptsize$\pm$1.1} & \textbf{48.6}{\scriptsize$\pm$0.5} & \textbf{58.6}{\scriptsize$\pm$0.4} \\
TailCalib $+$ split$^{\circ\dagger}$ & \textbf{79.3}{\scriptsize$\pm$0.3} & \textbf{82.7}{\scriptsize$\pm$0.3} & \textbf{87.9}{\scriptsize$\pm$0.3} & \textbf{44.7}{\scriptsize$\pm$1.0} & 48.4{\scriptsize$\pm$0.5} & 58.4{\scriptsize$\pm$0.5} \\
\midrule
\multicolumn{7}{l}{\emph{With the refit's two-fold rate selection inside the split}} \\
Refit on split & 77.6{\scriptsize$\pm$0.2} & 81.0{\scriptsize$\pm$1.2} & 87.0{\scriptsize$\pm$0.6} & 43.3{\scriptsize$\pm$1.2} & 48.1{\scriptsize$\pm$0.4} & 58.0{\scriptsize$\pm$0.5} \\
\bottomrule
\end{tabular}
}
\end{table*}

\subsection{The split at the first stage}
\label{app:stageone}
Training with the split at stage 1 (\cref{sec:stageone}) matches the ERM checkpoint (\cref{app:recipes}) in recipe, epochs, augmentation and seeds.
Because every epoch additionally traverses the split, the epoch lengthens by $12\%$ on Places-LT and $17\%$ on ImageNet-LT.
At the $\tau$ that tuned LA selects on the split for the ERM checkpoint ($1.25$ on Places-LT and $1.00$ on ImageNet-LT), $+$ LA subtracts $\tau\log\pi_c$, with $\pi_c$ the class prior of the first-stage training set.
In turn, $+$ cRT retrains the classifier on the same training pool, in which each split image carries the weight of one real image.
This is the pool, schedule and step budget of cRT $+$ split.
Furthermore, $+$ cRT runs once per seed at the rate selected on the split for cRT without it, $0.01$ (identical across seeds).

The step-matched control trains ERM only on the long-tailed set, with the identical recipe and epoch count.
Each epoch draws the same number of samples as one epoch of training that includes the split, via consecutive shuffled passes over the long-tailed set.
Consequently, the step-matched control takes the same number of SGD steps at the same learning rates as training with the split appended and draws each long-tailed image more often than ERM does.
For the split at stage 1, selecting $\tau$ within the split would require a dedicated network for every fold.
The distance of the transferred value from the optimum of this arm's checkpoint has not been measured.
\section{Robustness and Boundary Conditions}
\label{app:full}\label{app:released}\label{app:foundation}
\subsection{Additional results and sensitivity}

\paragraph{The shared rate at scale.}
At the shared rate $0.1$ of \cref{tab:largefull}, the refit reaches $35.8$ and $50.1$ on our checkpoints (three seeds).
On Places-LT, cRT changes little under two additional variants: the head is reinitialized as done in \citet{kang2020decoupling} ($-0.05$), and its budget is tripled ($-0.6$, three seeds).

\subsection{Long-tailed checkpoints released by others}
\begin{table*}[t]\centering\footnotesize\setlength{\tabcolsep}{3.5pt}
\caption{\textbf{Checkpoints released by others.}
Equal supervision: the refit on the split is compared with cRT that has the split added to its pool and runs at a rate chosen through two-fold validation inside that split.
\emph{Rate}: the rate selected for cRT $+$ split.
$\pm$ is the std across three repeated runs per checkpoint; in all three, cRT $+$ split trains on the same fixed bank of augmented long-tailed features.}
\label{tab:ceiling_full}\label{tab:exteq}
\resizebox{\ifdim\width>\linewidth\linewidth\else\width\fi}{!}{\begin{tabular}{llccc}
\toprule
Checkpoint & Benchmark & Refit on split & cRT $+$ split & Rate \\
\midrule
Decoupling CE & Places-LT & 39.02{\scriptsize$\pm$0.05} & 38.93{\scriptsize$\pm$0.02} & 0.01 \\
Decoupling CE & ImageNet-LT & 51.27{\scriptsize$\pm$0.04} & 51.43{\scriptsize$\pm$0.05} & 0.01 \\
MiSLAS & Places-LT & 42.19{\scriptsize$\pm$0.03} & 42.10{\scriptsize$\pm$0.01} & 0.01 \\
MiSLAS & ImageNet-LT & 53.60{\scriptsize$\pm$0.01} & 53.62{\scriptsize$\pm$0.03} & 0.01 \\
SADE & ImageNet-LT & 59.79{\scriptsize$\pm$0.04} & 59.79{\scriptsize$\pm$0.04} & 0.001 \\
BCL & ImageNet-LT & 58.90{\scriptsize$\pm$0.02} & 59.05{\scriptsize$\pm$0.04} & 0.01 \\
\bottomrule
\end{tabular}
}
\end{table*}

\paragraph{The large-scale block on released checkpoints.}
After conversion to our model format, we use the cross-entropy checkpoints released by \citet{kang2020decoupling} (\cref{tab:decoupling}) to repeat the comparison of \cref{tab:large,tab:largefull} at scale.
The converted models fall within $0.1$ points of the released test accuracy, with $30.1$ and $44.4$ compared against the reported $30.2$ and $44.4$.
Each retraining method runs the shared routine of \cref{sec:protocol} at its own rate, selected from $\{0.1,0.01,0.001\}$ on the split, without the extensions applied to our checkpoints.
Furthermore, $\tau$ is tuned on the split.
In contrast, the equal-supervision block keeps the shared rate $0.1$.
The comparison covers every classifier-stage method except SAMN, LOS, Prior2Posterior and multiplicative LA, which are not run on these checkpoints.
MiSLAS LAS and WB MaxNorm also have no split-fitting variant on these checkpoints.
The cRT and LWS classifiers that Kang \etal released are $-0.3$ to $+1.0$ points away from ours on their cross-entropy checkpoints.
Hence, the refit's lead over them does not depend on our retraining budget.

\paragraph{Equal supervision on released checkpoints.}
cRT with the split runs the shared routine on the released features, in the space the released classifier acts on, and warm-starts from that classifier.

\subsection{BS-cRT and the released head's constraint}
\label{app:bscrt}
\begin{table}[htbp]\centering\footnotesize\setlength{\tabcolsep}{3.5pt}
\caption{\textbf{BS-cRT on its own Balanced-Softmax checkpoints.}
Balanced test accuracy.
Every method starts from the first-stage checkpoint.
Every rate is selected on the split, two-fold within it where the method fits on it, except for the rows that run at the authors' rate.
These rows are BS-cRT at rate $0.01$ in the top block and BS-cRT trained with the authors' code in the bottom block.
Top: the recipe on the benchmark backbones, mean $\pm$ std over three seeds.
Bottom: the authors' code and configuration, one seed, with their reported means for comparison.
Bold: best per column of the top block.}
\label{tab:bscrt}
\resizebox{\ifdim\width>\linewidth\linewidth\else\width\fi}{!}{\begin{tabular}{lcc}
\toprule
Method & Places-LT & ImageNet-LT \\
\midrule
\multicolumn{3}{l}{\emph{Our implementation on the benchmark backbones, three seeds}} \\
Balanced-Softmax checkpoint (stage 1) & 34.53{\scriptsize$\pm$0.05} & 52.73{\scriptsize$\pm$0.17} \\
$+$ tuned LA & 35.37{\scriptsize$\pm$0.06} & 53.04{\scriptsize$\pm$0.16} \\
BS-cRT, rate $0.01$ (paper) & 35.08{\scriptsize$\pm$0.20} & 52.04{\scriptsize$\pm$0.20} \\
BS-cRT, rate selected & 35.35{\scriptsize$\pm$0.53} & 52.12{\scriptsize$\pm$0.11} \\
cRT $+$ split & 37.11{\scriptsize$\pm$0.27} & \textbf{54.15}{\scriptsize$\pm$0.11} \\
Refit on split & \textbf{37.38}{\scriptsize$\pm$0.22} & 54.02{\scriptsize$\pm$0.16} \\
\midrule
\multicolumn{3}{l}{\emph{The authors' code and configuration (ResNet-50, 200 epochs), one seed}} \\
Balanced-Softmax checkpoint (stage 1) & 28.03 & 50.96 \\
$+$ tuned LA & 28.67 & 51.09 \\
BS-cRT & 28.14 & 49.20 \\
cRT $+$ split & 30.11 & 52.28 \\
Refit on split & 30.39 & 52.07 \\
Published (stage 1 / BS-cRT) & 27.64 / 28.38 & 51.01 / 49.37 \\
\bottomrule
\end{tabular}
}
\end{table}

\begin{table*}[t]\centering\footnotesize\setlength{\tabcolsep}{3.5pt}
\caption{\textbf{Foundation backbone.}
CLIP ViT-B/16 checkpoints evaluated on ImageNet-LT and Places-LT.
Columns: balanced accuracy of the regime's classifier on the test split (own); tuned LA and cRT on the frozen features; refit on the balanced split.
On ImageNet-LT, LIFT~\cite{shi2024lift} is the mean over three training seeds, with $\pm$ the std across them.
Each remaining regime is a single run.
$\ddagger$: For at least one seed, the arm selects the minimum grid rate, $10^{-4}$, or, on the refit, the arm's two-fold choice within the split selects the same rate.}
\label{tab:clip}
\resizebox{\ifdim\width>\linewidth\linewidth\else\width\fi}{!}{\begin{tabular}{llrrrr}
\toprule
Regime & Benchmark & Own & LA, tuned $\tau$ & cRT & Refit on split \\
\midrule
CLIP ViT-B/16 zero-shot & ImageNet-LT & 66.8 & 66.8 & 73.5 & 72.4 \\
LIFT (AdaptFormer~\cite{chen2022adaptformer}, LA loss) & ImageNet-LT & 77.1{\scriptsize$\pm$0.04} & 77.1{\scriptsize$\pm$0.04} & 77.1{\scriptsize$\pm$0.06}$^{\ddagger}$ & 77.3{\scriptsize$\pm$0.02}$^{\ddagger}$ \\
CLIP ViT-B/16 zero-shot & Places-LT & 39.1 & 39.1 & 47.8 & 46.2 \\
LIFT (AdaptFormer, LA loss) & Places-LT & 51.5 & 51.4 & 51.6$^{\ddagger}$ & 51.9 \\
\bottomrule
\end{tabular}
}
\end{table*}

BS-cRT~\cite{terven2026strong} trains its own first stage, a bias-free cosine classifier at scale $30$ under Balanced Softmax.
Since BS-cRT does not run on an ERM checkpoint, we evaluate it in two ways on its own checkpoints (\cref{tab:bscrt}).
First, we run the code released by the authors using their configuration and the BS-cRT settings.
This run uses a from-scratch ResNet-50 trained for 200 epochs on each benchmark, each stage's final checkpoint, and BS-cRT at the authors' rate $0.01$.
With a single seed, the reproduced top-1 accuracy deviates from their reported means by at most $0.4$ points.
Second, on the benchmark backbones and first-stage recipes of \cref{sec:protocol}, we implement the BS-cRT recipe with three seeds.
For ImageNet-LT, BS-cRT's first stage in this implementation accumulates gradients over the two halves of every batch, so batch normalization sees 256 images rather than 512.

The refit and cRT $+$ split differ from BS-cRT in loss, sampling and head.
Both operate in the space of the first-stage classifier with a bias and unconstrained row norms, which are absent from BS-cRT's cosine head (\cref{app:bounds}).
On the benchmark backbones, BS-cRT's rates are selected on the split from $\{0.1,0.01,0.001\}$, including the authors' rate of $0.01$.
In two of three seeds for each benchmark, BS-cRT selects $0.001$, the smallest rate in that grid.
For the benchmark backbones, the grid's lower boundary may still account for part of the refit's advantage over BS-cRT on ImageNet-LT.
Given the split and the refit's rate selection, cRT comes within $0.32$ points of the refit on each of the eight checkpoints.
These eight checkpoints are three seeds per benchmark on the benchmark backbones and the two trained with the authors' code.

\paragraph{The refit with the released head's constraint kept.}
\label{app:constrained}
To measure the effect of relaxing the cosine heads, we also refit the cosine heads and Decoupling LWS while keeping the released head's constraint.
We include Decoupling LWS because the affine refit folds the LWS scales into an affine head.
Under this constraint, the refit shifts by $-0.2$ to $0.0$ points on the cosine heads of SADE, BCL, the Balanced-Softmax checkpoints (\cref{tab:bscrt}) and CLIP (\cref{tab:clip}).
When the scales alone are fitted, the Decoupling LWS refit outperforms the released LWS by only $+0.2$ points on both ImageNet-LT and Places-LT.
On Places-LT, every fit that adjusts only scales selects the grid's lowest rate.
Hence, the grid bounds this outcome.

\subsection{Foundation backbones}
\label{app:clip}

We once again apply tuned LA, cRT and the refit to the checkpoints of CLIP ViT-B/16~\cite{radford2021clip,dosovitskiy2021vit} for ImageNet-LT and Places-LT (\cref{tab:clip}).
The trained regimes use LIFT's released code~\cite{shi2024lift}.
On both benchmarks, the LIFT regime matches the test accuracy of LIFT~\cite{shi2024lift} to within $0.1$ points (\cref{tab:clip}).
\emph{Zero-shot} keeps CLIP and its text classifier frozen and performs no training.
The features are the $768$-dimensional outputs before the projection for the cosine classifier and the $512$-dimensional projected embeddings in the zero-shot variant.
None of these checkpoints has an equal-supervision arm.
These regimes are mostly single-run configurations.
The lowest grid rate, $10^{-4}$, also bounds some of these comparisons ($\ddagger$ in \cref{tab:clip}).

\begin{table*}[htbp]
\centering\footnotesize\setlength{\tabcolsep}{3.5pt}
\caption{\textbf{The strict label budget.}
The table reports the refit and the arm differences when $k$ balanced labels per class are used for fitting and selection, while \cref{fig:kcurve} plots the mean of each of the three arms.
Each seed averages its two draws, and $\pm$ is the std across the five seeds.
At $k=20$, the $k$ images are the whole split, but tuned LA and the refit follow the strict-budget procedure for each draw.
Therefore, this column can differ slightly from \cref{tab:holm,tab:largevalues}.
For the paired differences, $95\%$ class-bootstrap intervals are used.
At $k=1$, the rate $0.01$ is the reference used by the fitted arms in the parenthetical entries.
This rate is selected on the complete split and therefore lies outside the strict budget.
\emph{Refit, fixed updates}: each fitting procedure takes at least the SGD steps of 30 epochs at $k=20$, with rates as low as $10^{-4}$.}
\label{tab:e1}
\resizebox{\ifdim\width>\linewidth\linewidth\else\width\fi}{!}{\begin{tabular}{@{}lccccc@{}}
\toprule
& $k=1$ & $k=2$ & $k=5$ & $k=10$ & $k=20$ \\
\midrule
\multicolumn{6}{@{}l}{\emph{Places-LT}} \\
Refit & (33.1{\scriptsize$\pm$0.3}) & 34.2{\scriptsize$\pm$0.4} & 36.4{\scriptsize$\pm$0.6} & 37.3{\scriptsize$\pm$0.2} & 38.1{\scriptsize$\pm$0.2} \\
Refit, fixed updates & (33.2{\scriptsize$\pm$0.3}) & 34.1{\scriptsize$\pm$0.9} & 35.7{\scriptsize$\pm$0.5} & 37.4{\scriptsize$\pm$0.2} & 38.1{\scriptsize$\pm$0.2} \\
Refit $-$ tuned LA & ($-3.01$ $[-4.07, -1.97]$) & $-1.91$ $[-2.66, -1.17]$ & $+0.13$ $[-0.61, +0.88]$ & $+1.01$ $[+0.40, +1.63]$ & $+1.75$ $[+1.14, +2.36]$ \\
cRT $+$ split $-$ tuned LA & ($-1.15$ $[-1.76, -0.55]$) & $-0.77$ $[-1.37, -0.18]$ & $+0.08$ $[-0.41, +0.59]$ & $+0.82$ $[+0.39, +1.25]$ & $+1.58$ $[+1.16, +2.00]$ \\
Refit $-$ cRT $+$ split & ($-1.86$ $[-2.56, -1.19]$) & $-1.14$ $[-2.06, -0.25]$ & $+0.04$ $[-0.72, +0.77]$ & $+0.19$ $[-0.37, +0.76]$ & $+0.17$ $[-0.28, +0.63]$ \\
\midrule
\multicolumn{6}{@{}l}{\emph{ImageNet-LT}} \\
Refit & (49.7{\scriptsize$\pm$0.1}) & 51.0{\scriptsize$\pm$0.1} & 52.3{\scriptsize$\pm$0.1} & 52.9{\scriptsize$\pm$0.2} & 53.6{\scriptsize$\pm$0.2} \\
Refit, fixed updates & (48.3{\scriptsize$\pm$0.2}) & 51.0{\scriptsize$\pm$0.1} & 51.8{\scriptsize$\pm$0.1} & 52.1{\scriptsize$\pm$0.1} & 53.6{\scriptsize$\pm$0.2} \\
Refit $-$ tuned LA & ($-2.58$ $[-3.19, -1.94]$) & $-1.43$ $[-1.78, -1.08]$ & $-0.11$ $[-0.39, +0.18]$ & $+0.49$ $[+0.19, +0.79]$ & $+1.13$ $[+0.80, +1.46]$ \\
cRT $+$ split $-$ tuned LA & ($+0.17$ $[-0.15, +0.53]$) & $+0.01$ $[-0.20, +0.24]$ & $+0.45$ $[+0.23, +0.70]$ & $+0.78$ $[+0.53, +1.04]$ & $+1.22$ $[+0.94, +1.50]$ \\
Refit $-$ cRT $+$ split & ($-2.75$ $[-3.22, -2.29]$) & $-1.44$ $[-1.78, -1.13]$ & $-0.56$ $[-0.81, -0.31]$ & $-0.29$ $[-0.52, -0.05]$ & $-0.09$ $[-0.29, +0.12]$ \\
\bottomrule
\end{tabular}
}
\end{table*}

\paragraph{DINOv2 features.}
\label{app:dinov2}
The frozen DINOv2 ViT-B/14~\cite{oquab2024dinov2} features of~\cref{tab:frozen}, from the model without registers, are the class token extracted under the evaluation transform (bicubic resize to $256$, center crop to $224$, ImageNet normalization) for the long-tailed set, the split, and the test split.
These features are standardized with the long-tailed set's per-dimension mean and standard deviation.
DINOv2 uses Places205~\cite{zhou2014places} only for evaluation, even though Places images may appear in its web-crawled pretraining pool.
The linear probe used as the checkpoint's classifier is trained over 30 epochs at a rate of $0.1$ from random initial weights on the long-tailed set.
This probe uses plain cross-entropy and instance-balanced sampling, and otherwise the shared routine's optimizer.
Each retraining method follows the shared routine using a single unaugmented view of the features and, on the split, selects its rate from $\{0.1,0.01,0.001\}$.
For methods that fit on the split, the rate selection is two-fold within it.
The cRT grid also adds $0.3$ and the SAMN grid adds $10^{-4}$ and $10^{-5}$.
\section{Label-Budget Details and Statistical\texorpdfstring{\\}{ }Validation}
\subsection{The strict label budget}
\label{app:kcurve}

In \cref{fig:kcurve}, the balanced split supplies each arm with a per-class total of $k$ images, for both fitting and selection.
All three arms share the $k$ images, which are drawn twice for each of the five seeds.
The refit selects its rate two-fold within the $k$ images, and cRT $+$ split merges those images with the long-tailed set and selects its rate two-fold within the $k$ images.
Tuned LA selects $\tau$ on those images, with smaller values winning ties.
All of the refit's fits, fold fits included, are also run with at least the step totals for 30 epochs at $k=20$: 450 for Places-LT and 1,200 for ImageNet-LT, at rates as low as $10^{-4}$ (fixed updates in \cref{tab:e1}).
This run checks whether the refit falls behind at small $k$ because 30 epochs across $k$ images involve few SGD steps.
It shifts the mean of the refit by at most $0.7$ points on Places-LT and $1.4$ points on ImageNet-LT.
The refit's crossing does not move earlier.
With fixed updates, the class bootstrap resolves the refit's lead over tuned LA from $k=10$ on Places-LT and from $k=20$ on ImageNet-LT, and with 30 epochs from $k=10$ on both.

\paragraph{MetaSAug comparison.}
In \cref{tab:metasaug}, the left column uses the meta set drawn by MetaSAug's released code, over three seeds.
The right column uses the first of the two draws per seed under the strict label budget at $k=10$, over five seeds.
In the right column, cRT runs without split fitting at its own rate, selected on all 20 split images per class.
The interval reported for cRT $+$ split's lead over MetaSAug in this column is a paired $95\%$ $t$-interval over the five seeds.
\emph{Without meta step} is the change of one MetaSAug run per column when its meta step is removed, and \emph{Refreshed meta batch} is the corresponding change with a new meta batch each step.
The README of MetaSAug's code release reports a top-1 error of $52.33$, an accuracy of $47.67$.
Across all MetaSAug runs, a meta step changes no covariance entry by more than $2\times10^{-8}$ times the covariance's largest entry.
Removing the meta step changes the final classifier weights by at most $3\times10^{-8}$ and leaves the unrounded balanced accuracy unchanged.

\begin{table*}[t]\centering\footnotesize\setlength{\tabcolsep}{3.5pt}
\caption{\textbf{Holm correction and class bootstrap.}
The table gives the text's main paired tests, grouped by question, with uncorrected and Holm-adjusted~\cite{holm1979simple} $p$ for the primary family.
$\Delta$: the first arm minus the second, averaged over the five seeds.
$t$-interval: the paired $95\%$ interval across seeds, not corrected for multiplicity.
\emph{Class bootstrap}: the $95\%$ percentile interval, which adds the sampling variance of the test classes to that of the seeds; --: not computed.
In the rows labeled rate $0.1$, the arm given the split is the one with the highest mean test accuracy on that benchmark (\cref{tab:largefull}).
In these rows, the refit keeps its own selected rate.
\emph{Best method}: the oracle comparator, the method without the split that attains the top mean test accuracy (\cref{tab:largevalues}; on DINOv2 features, \cref{tab:frozen}). cRT $+$ split at $0.01$: as in the final block of \cref{tab:largefull}. On CIFAR, the arm given the split is the one with the highest mean test accuracy, at its own selected rate (\cref{tab:main}).}
\label{tab:holm}\label{tab:boot}
\resizebox{\ifdim\width>\linewidth\linewidth\else\width\fi}{!}{\begin{tabular}{lcrrrc}
\toprule
Test & $\Delta$ & $t$-interval & $p$ & Holm $p$ & Class bootstrap \\
\midrule
\multicolumn{6}{l}{\emph{Gain from fitting on the split}} \\
ImageNet-LT: cRT $+$ split vs cRT, own rates & $+1.40$ & $[+1.24, +1.55]$ & $<$0.001 & $<$0.001 & $[+1.05, +1.75]$ \\
Places-LT: cRT $+$ split vs cRT, own rates & $+3.67$ & $[+3.50, +3.84]$ & $<$0.001 & $<$0.001 & $[+2.79, +4.61]$ \\
\midrule
\multicolumn{6}{l}{\emph{Against the strongest method without the split}} \\
ImageNet-LT: cRT $+$ split vs best method, conventional & $+1.14$ & $[+1.08, +1.20]$ & $<$0.001 & $<$0.001 & $[+0.85, +1.43]$ \\
ImageNet-LT: refit vs best method, conventional & $+1.06$ & $[+0.94, +1.17]$ & $<$0.001 & $<$0.001 & $[+0.70, +1.42]$ \\
Places-LT: cRT $+$ split vs best method, conventional & $+1.13$ & $[+1.07, +1.20]$ & $<$0.001 & $<$0.001 & $[+0.33, +1.97]$ \\
Places-LT: refit vs best method, conventional & $+1.34$ & $[+1.30, +1.37]$ & $<$0.001 & $<$0.001 & $[+0.52, +2.16]$ \\
\midrule
\multicolumn{6}{l}{\emph{Same balanced labels and rate selection}} \\
ImageNet-LT: refit vs cRT $+$ split at $0.01$ & $-0.08$ & $[-0.16, -0.005]$ & 0.042 & 0.126 & $[-0.29, +0.12]$ \\
Places-LT: refit vs cRT $+$ split at $0.01$ & $+0.20$ & $[+0.13, +0.27]$ & 0.001 & 0.006 & $[-0.25, +0.65]$ \\
\midrule
\multicolumn{6}{l}{\emph{Shared rate $0.1$}} \\
ImageNet-LT: refit vs WB MaxNorm $+$ split, rate $0.1$ & $\phantom{+}0.00$ & $[-0.14, +0.15]$ & 0.940 & 0.940 & -- \\
Places-LT: refit vs TailCalib $+$ split, rate $0.1$ & $+0.17$ & $[+0.12, +0.21]$ & $<$0.001 & 0.005 & -- \\
\midrule
\multicolumn{6}{l}{\emph{Frozen DINOv2 features}} \\
ImageNet-LT, DINOv2: cRT $+$ split vs refit & $+0.15$ & $[+0.11, +0.19]$ & $<$0.001 & 0.004 & $[-0.08, +0.39]$ \\
ImageNet-LT, DINOv2: refit vs best method, conventional & $+0.30$ & $[+0.21, +0.40]$ & $<$0.001 & 0.005 & $[-0.01, +0.62]$ \\
Places-LT, DINOv2: cRT $+$ split vs refit & $+0.25$ & $[+0.17, +0.33]$ & $<$0.001 & 0.005 & $[-0.25, +0.74]$ \\
Places-LT, DINOv2: refit vs best method, conventional & $+0.47$ & $[+0.37, +0.56]$ & $<$0.001 & 0.001 & $[-0.11, +1.04]$ \\
\midrule
\multicolumn{6}{l}{\emph{CIFAR-LT, split arm against the refit}} \\
CIFAR-10-LT $\rho$=100: TailCalib $+$ split vs refit & $+1.76$ & $[+1.27, +2.26]$ & $<$0.001 & 0.005 & $[-1.52, +4.86]$ \\
CIFAR-100-LT $\rho$=100: TailCalib $+$ split vs refit & $+1.36$ & $[+0.01, +2.71]$ & 0.049 & 0.126 & $[+0.02, +2.73]$ \\
\bottomrule
\end{tabular}
}
\end{table*}

\subsection{Statistical tests, corrections and intervals}
\label{app:holm}

\paragraph{Paired $t$-tests and class bootstrap.}
The primary family consists of $16$ paired $t$-tests over seeds (\cref{tab:holm}).
This family covers the tests underlying the main comparisons in the main text, one per benchmark and question.
The intervals reported for the strict label budget, MetaSAug and the split at stage 1 lie outside this family.
The class bootstrap reports the $95\%$ percentile interval over $10{,}000$ replicates from the per-class test recalls.
Each replicate resamples the test classes and, jointly, the seeds, with each seed keeping its pair of arms.
At scale, a rerun at the same selected rates supplies the refit's per-class recalls, and its balanced accuracy deviates from the reported runs' by at most $0.02$ points per seed.
In the DINOv2 rows, the seeds are restricted to altering the linear probe and the sampling on a fixed feature set.
Hence, the $p$ in these rows covers fewer sources of variation than that of our checkpoint rows.

\paragraph{Test-split selection.}
The oracle comparator, the strongest arm given the split at the shared rate, and the strongest arm given the split on CIFAR are selected on the test split (\cref{app:hparams}).
However, the $p$ and the intervals for the rows that test them do not take that choice into account.
In the rows against the best method and at rate $0.1$, this choice favors the second arm and thus yields a conservative estimate of $\Delta$.
In contrast, in the two CIFAR rows, it favors the first arm, so their $\Delta$ and $p$ may be optimistic.

\twocolumn[{%
\centering\footnotesize\setlength{\tabcolsep}{3.5pt}\settabletype
\caption{\textbf{Balanced accuracy at scale, with and without fitting on the split: the values of \cref{tab:large}.}
Mean over five seeds; \emph{gain} is the per-seed paired difference.
All methods except ERM select a rate or closed-form parameter on the split, two-fold within it when they also fit on it.
The closed-form methods in the second block are not fitted on the split.
Bold: best per accuracy column.
Name qualifiers and $^\circ$ mark adaptations to the shared routine.}
\label{tab:largevalues}
{\small\begin{tabular}{lcccccc}
\toprule
& \multicolumn{3}{c}{Places-LT} & \multicolumn{3}{c}{ImageNet-LT} \\
\cmidrule(lr){2-4}\cmidrule(lr){5-7}
Split fitting & without & with & gain & without & with & gain \\
\midrule
ERM & 28.96 & -- & -- & 47.08 & -- & -- \\
\midrule
LA (post-hoc), tuned $\tau$ & 36.34 & -- & -- & 52.44 & -- & -- \\
$\tau$-norm, tuned $\tau$ & 36.67 & -- & -- & 51.94 & -- & -- \\
Prior2Posterior, tuned $\alpha$ & 35.69 & -- & -- & 52.28 & -- & -- \\
Multiplicative LA, tuned $\gamma$ & 36.68 & -- & -- & 52.46 & -- & -- \\
\midrule
LWS & 34.16 & 36.88 & $+2.71$ & 52.40 & 52.69 & $+0.29$ \\
cRT (warm start) & 34.25 & 37.92 & $+3.67$ & 52.25 & 53.65 & $+1.40$ \\
cRT with BS loss (warm start) & 35.24 & 37.60 & $+2.35$ & 52.37 & 53.39 & $+1.03$ \\
DisAlign calibration, CE loss & 34.18 & 36.94 & $+2.75$ & 52.38 & 52.71 & $+0.33$ \\
WB MaxNorm$^{\circ}$ & 34.98 & \textbf{38.14} & $+3.16$ & 52.43 & 53.73 & $+1.30$ \\
MiSLAS LAS$^{\circ}$ & 35.15 & 38.09 & $+2.94$ & \textbf{52.51} & \textbf{53.74} & $+1.23$ \\
SAMN$^{\circ}$ & \textbf{36.79} & 36.84 & $+0.05$ & 51.56 & 51.67 & $+0.10$ \\
LOS$^{\circ}$ & 35.87 & 36.19 & $+0.32$ & 51.50 & 51.86 & $+0.35$ \\
\midrule
FeatGauss & 34.29 & 37.59 & $+3.30$ & 52.30 & 53.32 & $+1.02$ \\
TailCalib$^{\circ}$ & 35.04 & 37.85 & $+2.81$ & 52.31 & 53.31 & $+1.01$ \\
\midrule
Refit on split & -- & 38.12 & -- & -- & 53.57 & -- \\
\bottomrule
\end{tabular}
}
\vspace{1.5em}
}]

\end{document}